\documentclass[10pt,twocolumn,letterpaper]{article}
\usepackage{cvpr}
\usepackage{booktabs}
\usepackage{multirow}
\usepackage{amsmath}
\usepackage{graphicx}
\usepackage{xspace}
\usepackage{microtype}

\definecolor{cvprblue}{rgb}{0.21,0.49,0.74}
\usepackage[pagebackref,breaklinks,colorlinks,allcolors=cvprblue]{hyperref}
\makeatletter
\@namedef{ver@eso-pic.sty}{2023/05/19}
\makeatother
\usepackage{pdfpages}
\def\confName{CVPR}
\def\confYear{2027}

\title{CardiacJEPA: Structure-Aware Joint Embedding Prediction for Cardiac Representation Learning}
\author{Tongxu Zhang$^{1,2,3}$\quad Songze Zhang$^{1,2}$\quad Jingyi Lyu$^{1,2}$\quad Caizhi Liao$^{3}$\quad Hongjian Shi$^{1}$\\[1ex]
{\small $^{1}$Guangdong Provincial Key Laboratory of Interdisciplinary Research and Application for Data Science,}\\
{\small Beijing Normal-Hong Kong Baptist University}\\
{\small $^{2}$Hong Kong Baptist University\qquad $^{3}$Shenzhen University of Advanced Technology}}

\begin{document}
\maketitle

\begin{abstract}
Recovering complete 3D cardiac surfaces from sparse imaging contours 
is challenging because cine MRI may contain sparse or misaligned slices, 
while echocardiographic views require spatial localization. 
We address a more fundamental problem: learning a transferable cardiac shape representation from heterogeneous reference surfaces. 
We introduce CardiacJEPA, 
a structure-aware JEPA framework that 
uses regional segmentation labels to guide masked patch prediction across multi-centre and 
multi-vendor cardiac datasets with different annotation schemes.
We also condition the encoder on physical scale to retain information relevant to ventricular volumes, 
align features across cine MRI cohorts, and use staged replay to incorporate whole-heart structures 
and myocardial tissue annotations, including scar and edema. 
CardiacJEPA achieves better cross-cohort transfer and label-efficient adaptation than Point-JEPA and Point-MAE. 
In label-efficient adaptation, 
the CardiacJEPA reduces EDV and ESV prediction errors by 16.5\% and 16.3\% with 25\% of the training patients with downstream phenotype labels.
We also build a cardiac surface completion pipeline, where 
CardiacJEPA achieves better reconstruction results from sparse short-axis contours 
and improves volume and ejection-fraction prediction after completion.
\end{abstract}

\begin{figure*}[t]
\centering
\includegraphics[width=\textwidth]{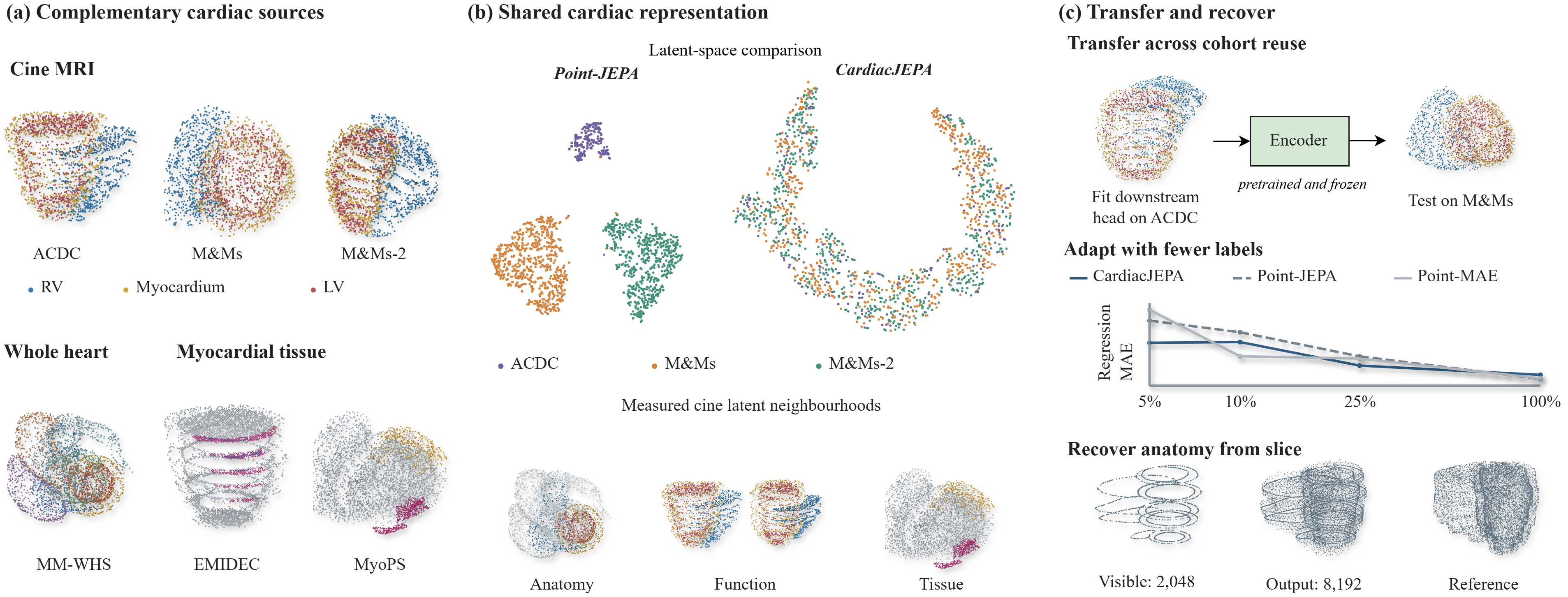}
\caption{\textbf{Learning a transferable cardiac prior from complementary evidence.}
(a) Real cine, whole-heart, and tissue surfaces supply regional annotations.
(b) One cardiac representation connects anatomical, functional, and tissue
content. (c) Cross-cohort reuse, label-efficient adaptation, and missing-anatomy
recovery evaluate its utility.}
\label{fig:task}
\end{figure*}

\section{Introduction}
Recovering a complete three-dimensional (3D) cardiac surface from sparse
two-dimensional (2D) contours is a practical reconstruction problem.
Cine cardiac magnetic resonance (CMR) samples anatomy in short- and long-axis
planes, leaving unobserved regions between slices; motion can also produce
inter-slice misalignment~\citep{beetz2023completion}.
In 2D echocardiography, the position and orientation of each view must first be
determined before its contours can constrain a 3D surface
~\citep{iijima2026echopose}. Spatial localization places the observations in a
common frame, while a shape prior supplies information about the anatomy
between and beyond the observed contours.

Existing methods make these requirements concrete. Beetz et al. recover
biventricular surfaces from sparse, misaligned cine MRI contours using
multi-class point-cloud completion~\citep{beetz2023completion}.
EchoPOSE estimates the 6D poses of sparse echocardiographic views and combines
them with a graph-harmonic shape model~\citep{iijima2026echopose}. Echo4DIR
uses a learned shape prior and multi-view consistency to reconstruct cardiac
geometry from sparse echo observations~\citep{liu2026echo4dir}.
These methods establish the practical role of cardiac priors in recovering
unobserved surfaces for subsequent structural and functional analysis.
However, these methods mainly focus on reconstructing cardiac anatomy from sparse observations, 
instead of learning a transferable cardiac shape representation across heterogeneous cardiac datasets that differ 
in acquisition centres, scanner vendors, and annotation schemes.

We address a more fundamental problem: learning a transferable cardiac shape
representation from heterogeneous reference surfaces.
These surfaces provide complementary anatomical information:
cine CMR captures ventricular geometry at end-diastole (ED) and end-systole (ES),
whole-heart CT/MR delineates the chambers and vessels,
and myocardial tissue annotations identify scar and edema.
Representing these annotations as surfaces gives them a shared geometric form
despite differences in image contrast, voxel spacing, and annotation schemes.
Our goal is to learn representations that transfer across cohorts 
and support downstream tasks when only limited labels are available. 
We evaluate them through cross-cohort transfer, label-efficient adaptation, 
and partial-surface completion.
Paired ED/ES features are further used to predict left ventricular volumes
(EDV and ESV) and ejection fraction (EF).

PointNet-family and transformer encoders learn directly from unordered geometry
~\citep{qi2017pointnet,qi2017pointnetplusplus,zhao2021pointtransformer}.
Masked point models reconstruct hidden coordinates or tokens
~\citep{pang2022pointmae,zhang2022pointm2ae}, and Point-JEPA predicts latent
embeddings of masked patches rather than individual observations
~\citep{saito2025pointjepa}. These objectives establish strong geometric priors.
However, masked point-cloud pretraining typically selects the target
surface patches without using the segmentation labels available
in cardiac datasets to guide target selection. 
As a result, they do not explicitly use the anatomical regions represented in these datasets to guide target selection.
In addition, coordinate normalization removes the physical-scale information
relevant to ventricular volumes.
Although representing images as surfaces reduces differences in image appearance, 
feature distributions can still vary across datasets and hinder cross-cohort transferring.


This raises a more fundamental question: 
how can heterogeneous anatomical annotations guide a shared predictive learning process without requiring a common label vocabulary or explicit correspondence across datasets? 
The cohorts differ in their anatomical coverage, patient populations, cardiac shape, 
physical size, disease composition, and surface sampling~\citep{campello2021mnms,vesal2021adapteverywhere}. 
Simply pooling these surfaces does not specify which regions should serve as prediction targets or how to retain previously learned information as new sources are introduced.


We introduce CardiacJEPA, a structure-aware JEPA framework that learns a shared cardiac representation $z_{\mathrm{card}}\in\mathbb{R}^{384}$ from heterogeneous reference surfaces. 
Compare with mapping different source annotations to a common label vocabulary, 
CardiacJEPA uses the available anatomical and tissue labels to select regional prediction targets within a shared latent prediction objective. 
The same tokenizer, online encoder, and predictor are shared across sources. 
Physical-scale conditioning retains information relevant to ventricular volumes. 
For comparable cine cohorts, balanced sampling and latent alignment reduce differences between their feature distributions. 
Whole-heart and tissue-annotated sources are then introduced in stages, with replay keeping earlier source-specific prediction objectives active.

Figure~\ref{fig:task} displays the data sources, the learned representation,
and its evaluation: (a) complementary cardiac surfaces from the cine CMR,
whole-heart imaging, and tissue annotations; (b) the shared representation
and latent neighborhoods across cine cohorts; (c) three downstream
evaluations: cross-cohort transfer, label-efficient adaptation with
5/10/25/100\% of the training labels, and recovery of missing anatomy from sparse slices.

CardiacJEPA achieves better cross-cohort transfer than Point-JEPA and Point-MAE across three cine cohorts. 
In label-efficient adaptation, 
it achieves better EDV and ESV prediction results across all label budgets, 
with particularly large improvements at 25\% labeled patients 
(16.5\% and 16.3\% lower MAE than Point-JEPA, respectively). 
It also achieves better recovery from sparse short-axis contours 
and improves volume and ejection-fraction prediction from the completed surfaces.

\section{Related Work}
Sparse reconstruction requires recovering missing anatomy between observed planes and
correcting inconsistent contours. Classical methods fitted regularized surfaces
to heterogeneous contours~\citep{villard2018surface} and used statistical shape
models for slice alignment~\citep{banerjee2021reconstruction}. 
Learned alternatives either inferred dense volumes for subsequent
isosurface extraction~\citep{xu2019ventricle},
deformed anatomical meshes~\citep{beetz2022meshunet,zhang2025survey,xiao2025slice2mesh}, or
optimized differentiable slicing meshes~\citep{luo2026slicing}.
Beetz et al. jointly addressed sparsity and misalignment through multi-class
point-cloud completion~\citep{beetz2023completion}; HeartFormer extended
semantic-aware completion to four chambers~\citep{ma2026heartformer};
VecHeart modeled the four chambers with part-specific latent queries and
inferred missing structures from sparse slices~\citep{chen2026vecheart}.
Neural Implicit Heart Coordinates encoded a common anatomical reference for
sparse-to-dense reconstruction~\citep{muffoletto2026nihc}, while CineMesh4D
modeled time-varying whole-heart geometry~\citep{liu2026cinemesh}.

Learned mesh priors supported reconstruction with unpaired echo and shape sequences~\citep{laumer2023heartmeshes};
UltraTwin used paired and pseudo-paired ultrasound/CT data for multi-view
reconstruction~\citep{yu2025ultratwin}. Other approaches included alternating pose/implicit-surface fitting~\citep{chen2026poseagnostic},
joint slice-pose and volumetric-field optimization in CardiacField~\citep{shen2025cardiacfield}, pose estimation followed by
graph-harmonic reconstruction in EchoPOSE~\citep{iijima2026echopose}, and
motion-aware world models for probe guidance in EchoWorld~\citep{yue2025echoworld}.
Those literatures establish surface recovery as a
concrete use for cardiac priors. Our study is to learn a reusable prior from
heterogeneous reference surfaces, testing its transfer across cohorts, limited labels, and incomplete geometry.

\paragraph{Cross-cohort cardiac learning.}
The M\&Ms challenge documented heterogeneity across centres, vendors, and
diseases~\citep{campello2021mnms}. Adversarial and moment-based alignment
addressed distribution shifts~\citep{ganin2016dann,chartsias2019sdnet,lu2022udavae}.
Adapt Everywhere combined point-cloud shape adaptation with feature alignment
for cross-modal cardiac segmentation~\citep{vesal2021adapteverywhere}.
Medical pretraining~\citep{zhou2021modelsgenesis,wu2024voco,gao2026mass}
and cardiac foundation models~\citep{christensen2024echoclip,jacob2025cmrfoundation,zhang2025vita,jacob2026mrjepa}
explored representation learning for medical image analysis.
However, how heterogeneous anatomical and tissue annotations can guide a shared predictive objective without requiring a common label vocabulary remains less explored. 
We address this by using source-specific labels to select regional prediction targets, 
aligning comparable cine cohorts, and retaining earlier source-specific objectives through staged replay.

\paragraph{Point-cloud completion.}
PCN used coarse-to-fine decoding~\citep{yuan2018pcn}; PoinTr and SnowflakeNet
modeled geometric context and hierarchical generation
~\citep{yu2021pointr,xiang2021snowflake}. SeedFormer propagated regional patch
seeds during upsampling~\citep{zhou2022seedformer}; medical upsampling targeted
anatomical details~\citep{zhang2025medpu}.
PointNet-family and Transformer architectures provided
geometric feature extraction backbones
~\citep{qi2017pointnet,qi2017pointnetplusplus,zhao2021pointtransformer}.
Masked pretraining reconstructed coordinates or tokens
~\citep{yu2022pointbert,pang2022pointmae,zhang2022pointm2ae}, while Point-JEPA
predicted patch representations~\citep{saito2025pointjepa}.
JEPA-Anything studied predictive modeling across heterogeneous
settings~\citep{cui2026jepaanything}. Now, CardiacJEPA proposes to learn
a cardiac predictive prior and evaluates the resulting representation
through a common completion decoder.

\section{Methodology}
\begin{figure*}[t]
\centering
\includegraphics[width=0.955\textwidth]{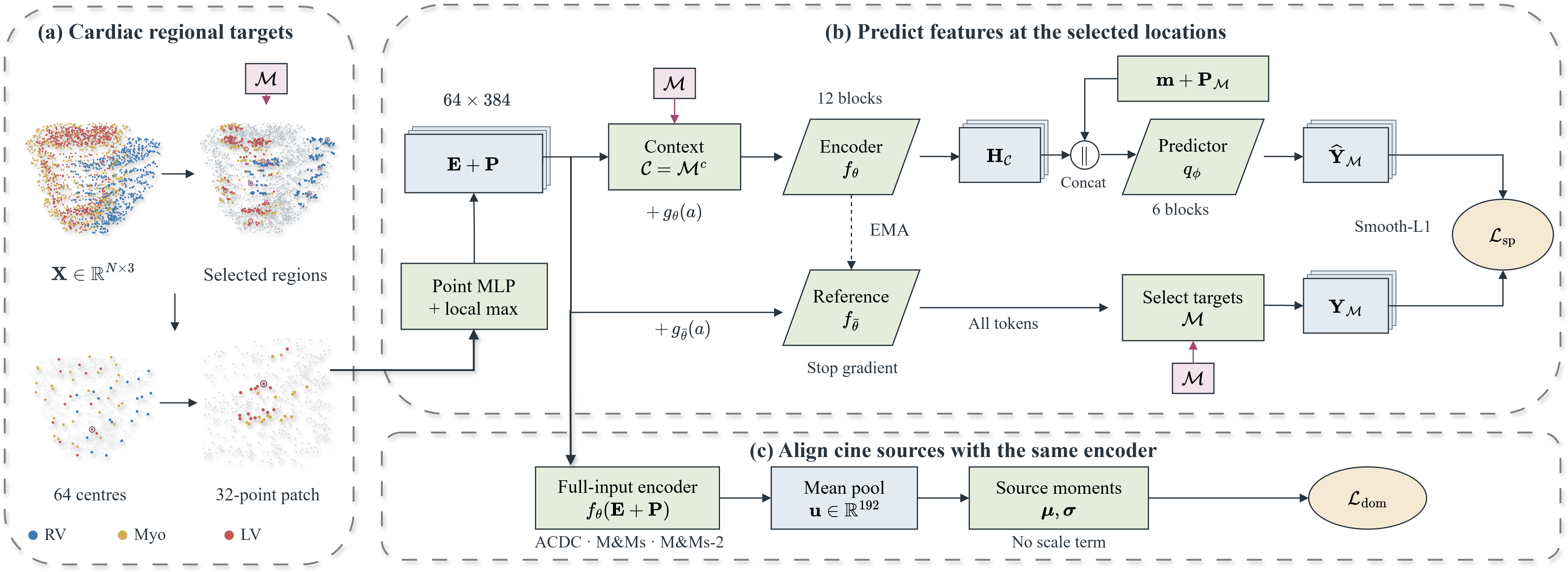}
\caption{\textbf{Source-adaptive targets in a shared predictive space.}
(a) Regional labels select target patches $\mathcal{M}$ from real surfaces.
(b) Context tokens and positional queries predict full-input EMA features;
each branch uses its own scale embedding. (c) A full-input online pass aligns
cine-source moments without scale conditioning. Staged replay retains earlier sources.}
\label{fig:architecture}
\end{figure*}

In this work, we introduce 
a framework (CardiacJEPA) that learns the geometric prior from complete reference surfaces,
as illustrated in Figure~\ref{fig:architecture}.
It shares one prediction space across multiple sources and adapts target
selection to their available labels. Physical-scale conditioning retains size,
alignment connects cine cohorts, and replaying integrates later sources.
All sources update one tokenizer, online encoder, and predictor. The
exponential-moving-average (EMA) encoder supplies target features.
Task-specific heads access the resulting global or local features.

\subsection{Surface tokens and latent prediction}
CardiacJEPA is inspired by the Point-JEPA framework~\citep{saito2025pointjepa} 
and adapts its point-cloud representation learning architecture to segmented cardiac surfaces.
For patient $i$, a segmented cardiac surface is represented as
$X_i={(x_n,s_n)}_{n=1}^{N}$, where $x_n\in\mathbb{R}^{3}$ is a physical
coordinate and $s_n$ denotes its dataset-specific anatomical segmentation label.
Cine surfaces are represented by 2,048 points, 
whereas static anatomy-annotated surfaces are represented by 4,096 points. 
Coordinates are centred and normalized for optimization, 
while the inverse transform and physical scale are retained. 
Image voxel spacing, the physical distance between adjacent voxels, 
is used for the image affining; 
the retained scale $a_i$ is the surface's physical radius.

Farthest-point sampling selects a group of centres $G=64$ and groups neighbouring
points with $K=32$. A PointNet-style tokenizer $T_\psi$ maps each local patch to a token of dimension $D=384$;
an MLP $p_\psi$ embeds its centre, and $g_\theta(a_i)$ embeds
the physical radius $a_i$. Denoting $\mathcal{N}_K(c_g)$ for the $K$ neighbours
of centre $c_g$, the input token is
\begin{equation}
u_{ig}=T_\psi\!\left(\{x_n-c_g\}_{n\in\mathcal{N}_K(c_g)}\right)
+p_\psi(c_g)+g_\theta(a_i).
\end{equation}
The online encoder $f_\theta$ uses the complete twelve-block Point-JEPA backbone.
The target encoder $f_{\bar\theta}$ has the same architecture and follows
\begin{equation}
\bar\theta\leftarrow\tau\bar\theta+(1-\tau)\theta,\qquad \tau=0.996.
\end{equation}
Here, $\theta$ and $\bar\theta$ denote the parameters of the online and target
encoders respectively, and $\tau$ is the exponential moving average (EMA)
momentum coefficient.
The target branch's scale MLP $g_{\bar\theta}$ follows the same EMA
updating rule, while tokenization and positional embeddings are shared
between branches.
Let $u_i^+$ denote the full set of target-branch tokens computed
using the EMA-updated scale MLP.
A predictor $q_\phi$, parameterized by $\phi$, estimates target-encoder
features at the masked locations
$\mathcal{M}\subseteq\{1,\ldots,G\}$
using six Transformer blocks
(Figure~\ref{fig:architecture}(b)).
Let $\mathcal C=\{1,\ldots,G\}\setminus\mathcal{M}$ be the context set,
$u_{i\mathcal C}$ be the corresponding context tokens, and
$c_{i\mathcal M}$ be the centres of the masked patches.

\begin{equation}
\mathcal{L}_{sp}=\frac{1}{|\mathcal{M}|}\sum_{g\in\mathcal{M}}
\rho\!\left(\hat h_{ig},\operatorname{sg}[h^+_{ig}]\right),
\end{equation}

\begin{equation}
\begin{aligned}
\hat Y_{i\mathcal M}&=q_\phi(f_\theta(u_{i\mathcal C}),c_{i\mathcal M}),\\
Y_{i\mathcal M}&=[f_{\bar\theta}(u_i^+)]_{\mathcal M},
\end{aligned}
\end{equation}
where $\hat h_{ig}$ and $h^+_{ig}$ are the corresponding predicted
and target features in $\hat Y_{i\mathcal M}$ and $Y_{i\mathcal M}$, respectively;
$\rho$ denotes Smooth-L1 loss, and $\operatorname{sg}$ stops gradient decreasing
through the target features.
The full-surface frozen representation used in downstream evaluation is

\begin{equation}
z_{\mathrm{card}}(X_i)=G^{-1}\sum_{g=1}^{G}
[f_{\bar\theta}(u_i^+)]_g
\in\mathbb{R}^{384}.
\end{equation}

\subsection{Cardiac predictive conditioning}
\paragraph{Structured target selection.}
Figure~\ref{fig:architecture}(a) illustrates regional target selection.
KNN neighbourhoods define local patches, and regional labels determine
which patch centres are selected as prediction targets.
The number of target patches is set to
$m=\operatorname{round}(0.2G)=13$. Cine samples allocate targets
across LV, RV, and myocardium; MM-WHS uses the structures present in each
whole-heart sample; EMIDEC and MyoPS prioritize scar, no-reflow, or edema
patches before filling the remaining mask quota. Let $R_i$ be the structures
present in sample $i$ and $m=|\mathcal{M}|$. The balanced-present sampler
assigns
\begin{equation}
k_{ir}=\left\lfloor\frac{m}{|R_i|}\right\rfloor
+\mathbf{1}\!\left[r\leq m\bmod |R_i|\right],\quad r\in R_i,
\end{equation}
then samples up to $k_{ir}$ patches uniformly from each region and fills any
remainder from unused patches. For tissue annotations, $R_i$ contains the lesion
present, so lesion-bearing targets are first selected. 
Regional labels guide target patch selection. The selected patches are
excluded from the context sequence, and the predictor estimates their
target-encoder embeddings from the remaining context tokens and target
positions.

\paragraph{Physical scale.}
Unit-radius normalization removes physical scale, and with its information
relevant to ventricular volumes. CardiacJEPA adds
$g_\theta(a_i)=\operatorname{MLP}(\log(a_i/100))$ to each patch token, where $a_i$
is the physical surface radius in mm. This retains volume-relevant scale while operating the
geometric tokenizer operate in normalized coordinates. EDV, ESV, and EF are not used
during representation learning.

\paragraph{Dataset alignment.}
The content branch in Figure~\ref{fig:architecture}(c) aligns the mean and
standard deviation of mini-batch latent distributions for cine domains $a$ and $b$:
\begin{equation}
\mathcal{L}_{dom}=\frac{1}{D|\mathcal{P}|}\sum_{(a,b)\in\mathcal{P}}
\left(\|\mu_a-\mu_b\|_2^2+\|\sigma_a-\sigma_b\|_2^2\right).
\end{equation}
This training regularizer complements dataset-balanced sampling by reducing
source-dependent offsets in feature statistics. It acts on learned features,
not on a preprocessing-time registration of cohorts into an identical shape.
Here moments are computed from pooled online content-only features without
the scale embedding, and let $\mathcal{P}$ denote the set of pairs of cine domains present in the batch.
Cine cohorts share ventricular labels and phases, so we apply cine cohorts to
their comparable content statistics. Whole-heart and tissue-annotated sources enrich
different structures and lesion content through predictive targets and replay.

\subsection{Unified multi-source training}
Training proceeds in three stages. Stage~1 applies dataset-balanced cine
pretraining to ACDC, M\&Ms, and M\&Ms-2. Stage~2 combines each cine replay
batch with an MM-WHS anatomy batch. Stage~3 retains cine and anatomy replay and
alternates EMIDEC and MyoPS tissue-annotation batches. The final-stage objective is
\begin{equation}
\mathcal{L}_{S3}=\mathcal{L}_{cine}+0.05\mathcal{L}_{dom}
+0.25\mathcal{L}_{anat}+0.50\mathcal{L}_{tissue}.
\end{equation}
Each source term is the expectation of $\mathcal{L}_{sp}$ under its balanced
loader, $\mathcal{L}_{cine}=\frac{1}{3}\sum_{d\in\{A,M,M2\}}
\mathbb{E}_{X\sim d}[\mathcal{L}_{sp}(X)]$; $\mathcal{L}_{anat}$ and
$\mathcal{L}_{tissue}$ are the analogous whole-heart anatomy and tissue terms. 
Replay keeps the cine and anatomy prediction constraints active when smaller tissue
cohorts are introduced. The stages run for 100/50/30 epochs. We use a fixed,
manually specified weighting schedule: anatomy receives weight 0.5 in
Stage~2 and 0.25 during Stage~3 replay, while the newly
introduced tissue source receives 0.5. This prioritizes learning new regional content while
maintaining earlier prediction constraints. Cine retains unit weight and
alignment acts as an auxiliary regularizer with weight 0.05. 


\subsection{Representation interfaces for evaluation}
The encoder produces local patch features and a global cardiac vector.
Downstream prediction heads use these features. Let
$H(X)=[h_1,\ldots,h_G]\in\mathbb{R}^{G\times D}$ denote the
full-input features from the encoder, and let $q(\cdot)$ be a
pooling operator. We define
\begin{equation}
\begin{aligned}
z^{g}(X)&=q(H(X)), & z^{\ell}(X)&=H(X),\\
z^{r}(X)&=\frac{z^{g}(X)}{\|z^{g}(X)\|_2}.
\end{aligned}
\end{equation}
Here, $z^g$ is the global representation, $z^r$ is its
normalized form for retrieval, and $z^\ell$ contains local patch features.
The exported frozen features use EMA encoder outputs,
while matched MLP and spatial decoders use online encoder outputs.
With mean pooling and EMA features, $z^g(X)$ is equivalent
to $z_{\mathrm{card}}(X)$ in Eq.~(5).
The main completion benchmark passes global and local online features
through a common adapter to the official SeedFormer
decoder~\citep{zhou2022seedformer}.

Frozen cine functional and structural probes use features from
both ventricular states. Their paired representation is
\begin{equation}
\begin{aligned}
z^{\Delta}&=[z^g(X^{ED}),z^g(X^{ES}),\\
&\hspace{15mm}z^g(X^{ES})-z^g(X^{ED})].
\end{aligned}
\end{equation}
For the frozen Ridge benchmark, the regression head takes
$z^\Delta$ together with the ED/ES physical radii and their
cubic values as input.
The same pooling and head capacity are used across encoders
to compare their pretrained features.
Full-backbone adaptation protocols are specified alongside their
results, separating accessible frozen information from supervised adaptation.

\section{Experimental Setup}
\subsection{Datasets and splits}
The official cine cohort contains 766 patients and 1,532 ED/ES samples:
ACDC (100), M\&Ms (345), and M\&Ms-2 (321). ACDC supplies cine cardiac
structure labels~\citep{bernard2018acdc}, while M\&Ms supplies multi-centre
and multi-vendor variation~\citep{campello2021mnms}. The combined
patient-level split is 415/84/267 for training/validation/test.
MM-WHS contains 40 static shapes (20 CT, 20 MR) with a 28/6/6 split
and seven anatomical structures~\citep{zhuang2019mmwhs}.
EMIDEC contains 100 late-gadolinium-enhancement (LGE) shapes with a
79/9/12 split~\citep{lalande2022emidec}.
The processed MyoPS cohort contains 25 multi-sequence CMR shapes with
a 15/5/5 split~\citep{zhuang2023myops}. All observations from one
patient remain in the same partition.

\subsection{Baselines and protocols}
We compare our implementations of PointNet, PointNet++, Point
Transformer, Point-MAE, and Point-JEPA. The encoder benchmark uses
the same inference points, downstream splits, scale inputs, and head
families. Generic cine self-supervised learning (SSL) uses 180 epochs because CardiacJEPA and
the full cardiac-prior MAE recipe use stage-wise schedules of
100/50/30 epochs.
The supplement records these training recipes.
Evaluation addresses four linked questions: whether the representation
transfers across cine cohorts and few-shot label budgets, whether it
recovers missing cardiac surfaces, whether the recovered surfaces
preserve volume and EF under a fixed predictor, and which design
components matter.
Source-introduction controls test how whole-heart and tissue pretraining
affect ED/ES reuse. LV function is evaluated using imaging-biomarker
probes based on $z_{\mathrm{card}}$, while fixed regression models
applied after completion test whether the recovered geometry retains
functional information.

Paired Ridge regression on frozen ED/ES features predicts cardiac
phenotypes. Cross-dataset evaluation fits the regressor on one cine
source and tests it on another, yielding six ordered source-to-target
directions. Pretraining uses the training patients from all three
sources. The canonical few-shot protocol fine-tunes the full backbone
using 5/10/25/100\% of the training patients under matched physical-scale
inputs, head capacity, and optimization settings. The test cohort
remains unchanged across label budgets.
Full schedules are given in the supplement. For each frozen cine
biomarker endpoint $t$, all encoders use the same paired regression model:
\begin{equation}
\begin{aligned}
\hat y_{it} &= h_t\bigl([z_i^{\Delta},a_i^{ED},a_i^{ES},\\
&\qquad (a_i^{ED})^3,(a_i^{ES})^3]\bigr),\\
\min_{w_t,b_t}\quad
&\sum_i\ell_t(\hat y_{it},y_{it})
+\lambda\|w_t\|_2^2,
\end{aligned}
\end{equation}
where $z_i^{\Delta}$ concatenates ED, ES, and ES-minus-ED features.
Here, $h_t(v)=w_t^\top v+b_t$ is the Ridge regression head,
where $w_t$ and $b_t$ are its weight vector and bias, respectively.
Physical scale is embedded during CardiacJEPA encoding. All primary
Ridge heads receive the same ED/ES radii. Here, $\ell_t$ denotes
squared error for functional probes. Retrieval uses normalized features,
while completion uses the same global/local adapter, SeedFormer decoder,
and full-backbone adaptation budget across encoders.

Uncertainty is estimated using patient-level bootstrap resampling.
Imaging-biomarker predictions are evaluated using MAE (in mL or
percentage points) and Pearson correlation. Completion is evaluated
using squared Chamfer distance (CD$^2$), Hausdorff distance (HD),
the 95th-percentile Hausdorff distance (HD95), and average symmetric
surface distance (ASSD). Resampling and optimization details are
reported in the supplement.

\subsection{Implementation details}
CardiacJEPA pretraining uses 2,048 points for cine surfaces 
and 4,096 points for static anatomy and tissue-annotated surfaces, 
with 64 groups of 32 neighbours each.
Models are selected based on validation objectives; 
downstream comparisons use the same splits, heads, 
and optimization settings within each task. 
Spatial decoder protocols use their specified point subsamples. 
The supplement details stage exposure and representation interfaces. 
The primary frozen comparison extracts Point-MAE features from the same 2,048 stored points
and uses validation-best checkpoints throughout. 
The standard deviation (SD) across three few-label runs measures downstream-seed variability, 
with one fixed pretrained checkpoint per encoder.

\section{Results}
We evaluate four questions that mirror the challenges above: transfer
across cohorts and label budgets, geometric recovery of missing anatomy,
whether recovered surfaces preserve clinical volume and EF measures, and
which components of the cardiac design matter.

\subsection{Cross-cohort transfer and label efficiency}
Table~\ref{tab:transfer} evaluates frozen paired-feature probes across
cohorts. In the full-backbone comparison, CardiacJEPA achieves Ridge
MAEs of 33.01/37.44/10.29 for EDV/ESV/EF, respectively, compared with
76.13/73.27/18.44 for the full Point-JEPA. Using a shared two-layer
MLP, CardiacJEPA achieves MAEs of 29.96/29.84/10.14, compared with
89.36/113.18/25.87 for Point-JEPA. 
The supervised PointNet++ and Point Transformer achieve lower mean EF errors. 
Their encoders use target-cohort training labels.
The supplement reports patient-level intervals, encoder-seed
replication, and numerical few-shot results.

The two head families reveal complementary properties of the features.
Ridge measures how much information is accessible through a regularized
linear mapping; the shared MLP tests whether modest nonlinear adaptation
can recover the same endpoints across cohorts. CardiacJEPA outperforms
the generic SSL encoders with both head families. Under the MLP, its
EDV/ESV errors are also lower than those of the supervised PointNet++
(38.67/33.88) and Point Transformer (36.98/33.79). 

\begin{table}[t]\centering\small
\caption{\textbf{Transfer with full public point encoders.}
EDV/ESV/EF MAE (mL/mL/pp) under identical frozen paired-feature heads;
within/cross average three/six directions. Ridge and the three-seed MLP use
the same ED/ES radii and cubic radii. PointNet, PointNet++ and Point Transformer
are full supervised encoders with cine training labels. Bold marks lowest endpoint means. The self-supervised rows span coordinate
reconstruction and latent prediction, the two objective families ablated in
Table~\ref{tab:designchecks}.}
\label{tab:transfer}\setlength{\tabcolsep}{4pt}
\resizebox{\linewidth}{!}{\begin{tabular}{llccc}\toprule
Paradigm & Encoder & Ridge: within & Ridge: cross & MLP: cross\\\midrule
\multirow{3}{*}{Supervised}
& PointNet~\citep{qi2017pointnet} & 25.80/21.19/8.39 & 87.23/57.44/20.34 & 94.05/70.06/20.90\\
& PointNet++~\citep{qi2017pointnetplusplus} & 26.21/\textbf{21.15}/7.25 & \textbf{30.19}/\textbf{28.51}/9.37 & 38.67/33.88/\textbf{8.94}\\
& Point Transformer~\citep{zhao2021pointtransformer} & 29.03/22.23/7.63 & 32.60/28.60/\textbf{9.17} & 36.98/33.79/9.26\\\midrule
SSL: coord.\ reconstr. & Point-MAE~\citep{pang2022pointmae} & 22.74/25.85/7.14 & 265.89/289.01/74.86 & 201.55/216.26/39.75\\\midrule
\multirow{2}{*}{SSL: latent prediction}
& Point-JEPA~\citep{saito2025pointjepa} & 24.12/28.43/7.48 & 76.13/73.27/18.44 & 89.36/113.18/25.87\\
& CardiacJEPA & \textbf{18.57}/22.19/\textbf{6.39} & 33.01/37.44/10.29 & \textbf{29.96}/\textbf{29.84}/10.14\\
\bottomrule\end{tabular}}\end{table}

\begin{figure}[t]\centering
\includegraphics[width=\linewidth]{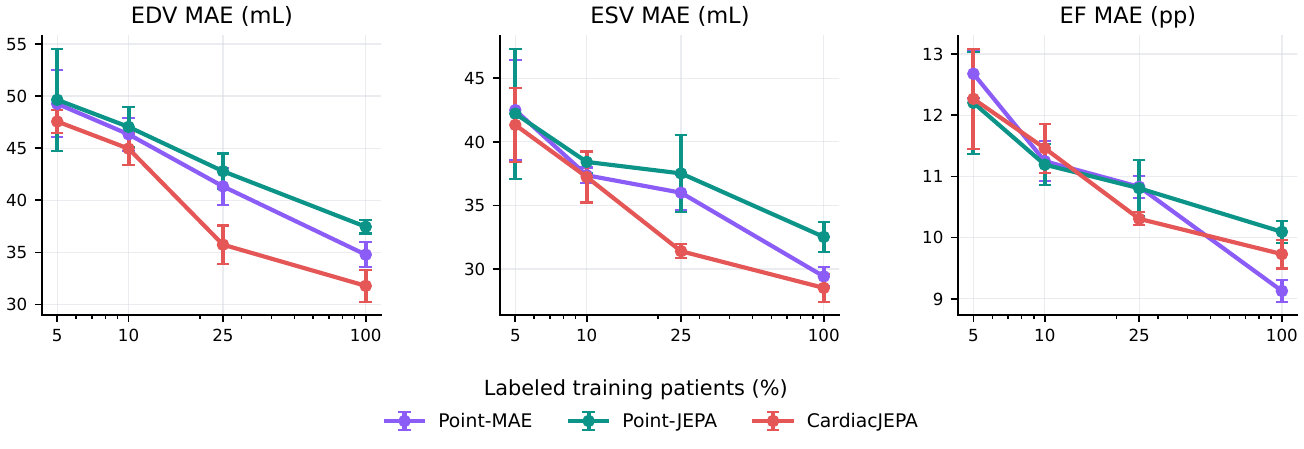}
\caption{\textbf{Label-efficient adaptation across point encoders.}
Point-MAE and Point-JEPA use complete public encoders; CardiacJEPA uses
the complete Point-JEPA backbone with cardiac pretraining, on the joint cine
pool with 5/10/25/100\% of labelled patients.
Mean$\pm$SD over three downstream seeds; physical information, head capacity,
and the 267-patient test cohort are common.}
\label{fig:fewshot}\end{figure}

\paragraph{Few-shot adaptation.}
Figure~\ref{fig:fewshot} compares complete public Point-MAE and Point-JEPA
encoders with CardiacJEPA under equal physical information and common head
capacity. All use the same patient subsets and 50-epoch full-backbone
adaptation. CardiacJEPA has the lowest mean EDV and ESV errors at all
three scarce-label budgets and the lowest mean error in seven of nine
endpoint--budget settings (all but EF at 5\% and 10\% labels). At 25\% labels its EDV/ESV/EF errors are
35.74/31.39/10.31, compared with 42.79/37.51/10.81 for Point-JEPA.

Numerical results and paired patient-bootstrap intervals are reported in
the supplement.

The label-budget comparison is particularly informative for ventricular
volumes: at 25\% labels CardiacJEPA is also below Point-JEPA trained with
all labels (37.46/32.52 mL) and below Point-MAE's 41.33/35.99 mL.
EF remains a distinct endpoint: it combines both ventricular
states, and its ranking need not follow either volume alone.

\subsection{Geometric recovery from sparse slice contours}
We evaluate the acquisition setting for which the prior is designed: the model
observes only 2D contours subsampled by arc length from annotated short-axis
stacks, with five planes used for training and 3, 5, or 7 planes at test time.
A mapping layer brings global and local encoder features to a common
1,024-dimensional interface before the official SeedFormer
decoder~\citep{zhou2022seedformer}; the encoder, mapping layer, and decoder
are fine-tuned together for 150 epochs with shared splits and checkpoint
selection. Each input contains 2,048 observed points and is completed to
8,192. We also compare two task-specific baselines:
PCCN~\citep{beetz2023completion} and HeartFormer~\citep{ma2026heartformer},
both of which also use semantic contour labels as input. The supplement
adds a controlled cap-occlusion benchmark.

\begin{table}[t]\centering\small
\caption{\textbf{Completion from sparse short-axis contours.}
Missing-region CD$^2$ (mm$^2$) on the 267 test patients, with 5-plane
contour inputs in training. PCCN and HeartFormer are paper-based
reimplementations that additionally read semantic contour labels.
Full metrics and cases are in the supplement.}
\label{tab:clinicalsparsemain}
\setlength{\tabcolsep}{5pt}
\resizebox{0.85\linewidth}{!}{\begin{tabular}{lrrr}\toprule
Encoder & 3 planes & 5 planes & 7 planes\\\midrule
PCCN~\citep{beetz2023completion} & 23.75 & 16.75 & 16.59\\
Point-MAE~\citep{pang2022pointmae} & 25.51 & 14.26 & 13.46\\
Point-JEPA~\citep{saito2025pointjepa} & 33.17 & 17.50 & 14.21\\
HeartFormer~\citep{ma2026heartformer} & 23.10 & 13.27 & 12.99\\
CardiacJEPA & \textbf{22.55} & \textbf{12.71} & \textbf{11.36}\\
\bottomrule\end{tabular}}\end{table}

\begin{figure}[t]\centering
\includegraphics[width=\linewidth]{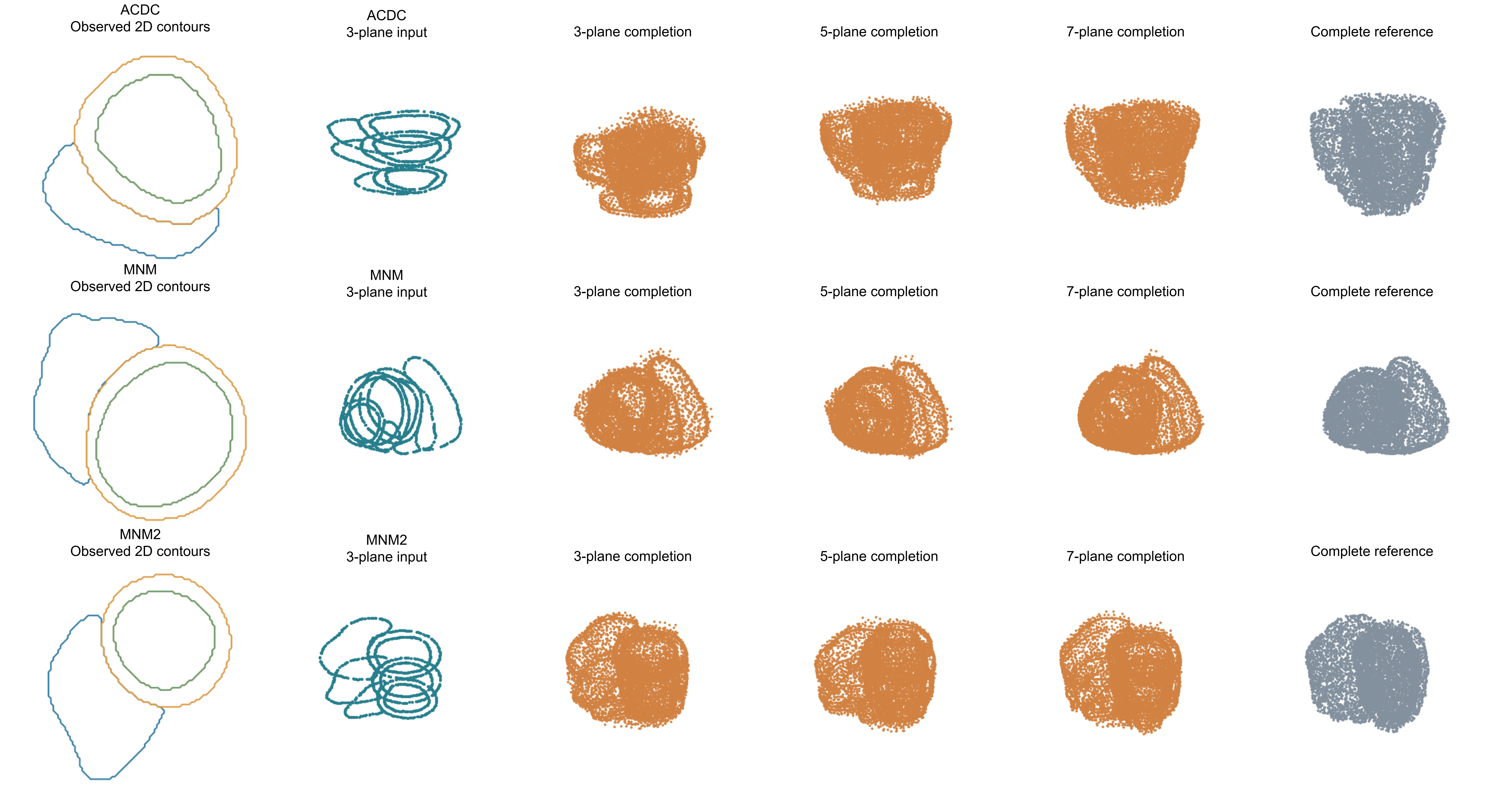}
\caption{\textbf{Completion from sparse short-axis contours.}
Observed contours, the 3-plane input, 3/5/7-plane completions, and the
complete reference; one test case per cine cohort (CardiacJEPA).}
\label{fig:clinicalsparsecases}\end{figure}

Table~\ref{tab:clinicalsparsemain} reports missing-region recovery results.
CardiacJEPA achieves the lowest missing-region CD$^2$ at every plane count, 
followed by HeartFormer. Both outperform Point-MAE, Point-JEPA, and PCCN.
On whole-surface CD$^2$ and HD95,
CardiacJEPA achieves the lowest errors at every plane count (supplement).
Figure~\ref{fig:clinicalsparsecases} shows completions across the three
cohorts: the recovered regions already capture the ventricular shapes
with only three planes.

\subsection{Volume and EF after recovery}
\begin{figure}[!t]\centering
\includegraphics[width=0.85\linewidth]{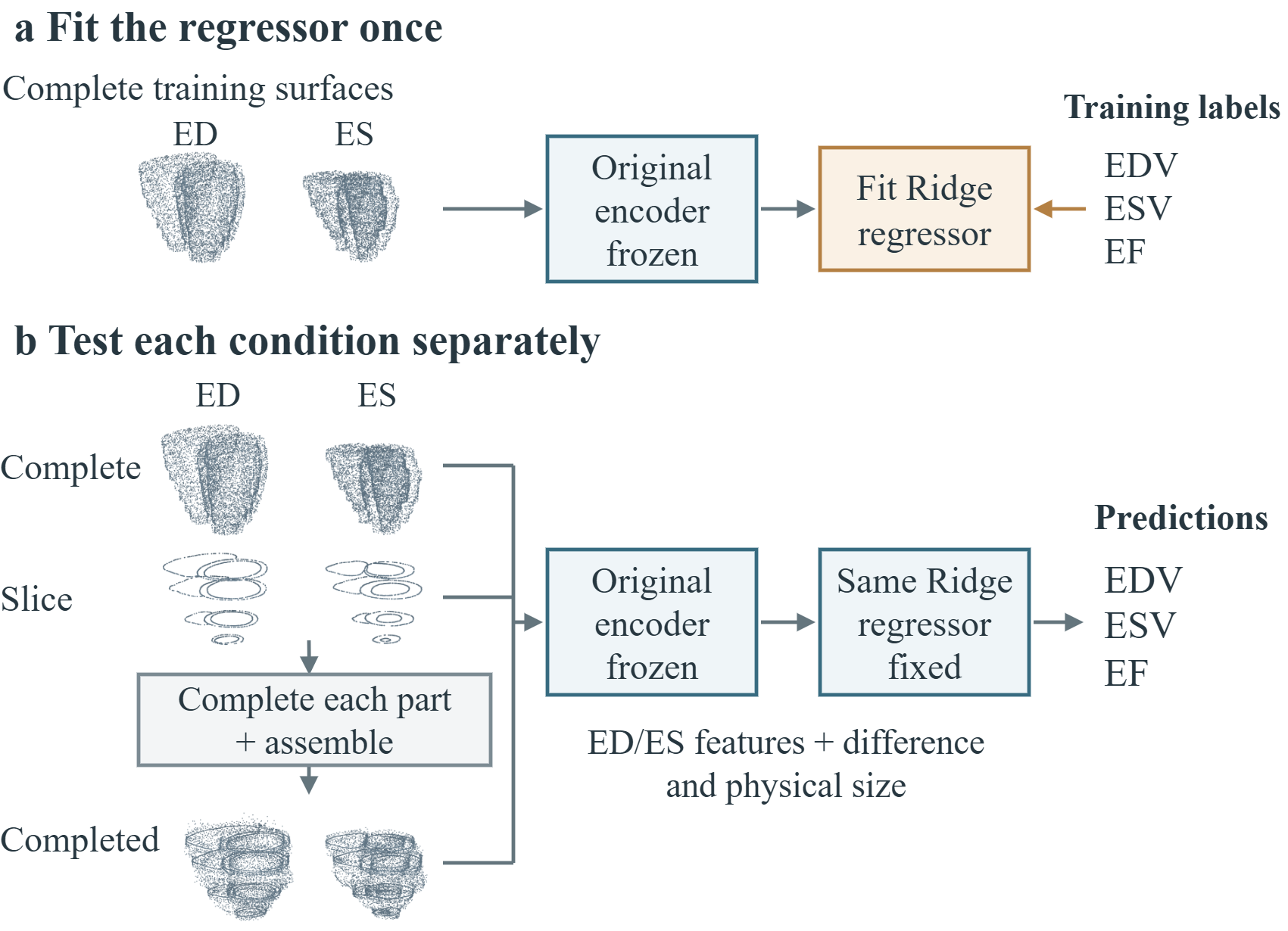}
\caption{\textbf{Volume and EF prediction.}
For each model and training cohort, fit the regressor on complete training surfaces (a),
then compare the three ED/ES input conditions with the original encoder
and regressor fixed (b). The trained completer recovers each structure
before assembly.}
\label{fig:completionvolumeflow}\end{figure}

Volume and EF are the clinical endpoints that motivate this recovery task.
We test whether recovered surfaces preserve them under a fixed predictor.
Figure~\ref{fig:completionvolumeflow} summarizes the readout: the pretrained
encoder and a source-fitted Ridge head are frozen, and complete, sparse, and
completed ED/ES surfaces are passed through them without updating either.
Sparse and completed inputs are resampled to 2,048 points and normalized
independently.

\begin{table}[t]\centering\small
\caption{\textbf{Volume and EF prediction from sparse and completed contours.}
Frozen encoder with a source-fitted Ridge head; five-plane inputs;
within-cohort EDV/ESV/EF MAE (mL/mL/pp).
Complete is a same-format surface reference (format-shift diagnostic in the
supplement).}
\label{tab:sparsevolume}
\setlength{\tabcolsep}{3pt}
\resizebox{\linewidth}{!}{\begin{tabular}{llrrr}\toprule
Encoder & Input & EDV & ESV & EF\\\midrule
CardiacJEPA & Complete surface & 25.57 & 28.74 & 7.72\\
 & Sparse contours & 94.19 & 74.65 & 20.64\\
 & Completed & 40.01 & 46.21 & 11.65\\
\midrule
Point-JEPA~\citep{saito2025pointjepa} & Complete surface & 43.39 & 50.09 & 12.61\\
 & Sparse contours & 136.94 & 79.07 & 17.80\\
 & Completed & 59.09 & 74.33 & 15.12\\
\midrule
Point-MAE~\citep{pang2022pointmae} & Complete surface & 103.04 & 183.22 & 34.15\\
 & Sparse contours & 71.22 & 45.68 & 13.61\\
 & Completed & 134.69 & 235.02 & 38.85\\
\bottomrule\end{tabular}}\end{table}

Table~\ref{tab:sparsevolume} reports the within-cohort results at five
planes. Completing the contours recovers most of the functional signal:
CardiacJEPA's EDV/EF errors decrease from 94.19~mL/20.64~pp for raw
contours to 40.01~mL/11.65~pp after completion, approaching the
same-format complete reference (25.57~mL/7.72~pp), whereas both generic
encoders retain substantially higher errors than their respective
complete references. Point-MAE's within-cohort readout is inconsistent:
its sparse-contour inputs produce lower errors than its complete
reference, and completion increases the errors further. The supplement
reports the cross-cohort readout, the full plane sweep, and the per-model
format-shift diagnostic relative to Table~\ref{tab:transfer}.

\subsection{Ablation study}
\begin{table}[t]\centering\small
\caption{\textbf{Cardiac priors on Point-MAE and Point-JEPA backbones.}
Cross-cohort EDV/ESV/EF MAE (mL/mL/pp) with the same frozen MLP protocol.
The Point-MAE pair serves as an exposure-matched control, 
while the Point-JEPA pair compares generic pretraining with CardiacJEPA.}
\label{tab:designchecks}
\setlength{\tabcolsep}{3pt}
\resizebox{\linewidth}{!}{\begin{tabular}{llrrr}\toprule
Backbone & Cardiac prior & EDV & ESV & EF\\\midrule
Point-MAE~\citep{pang2022pointmae} & Off & 201.55 & 216.26 & 39.75\\
 & On & 103.94 & 141.89 & 35.64\\
\midrule
Point-JEPA~\citep{saito2025pointjepa} & Off & 89.36 & 113.18 & 25.87\\
 & On & 29.96 & 29.84 & 10.14\\
\bottomrule\end{tabular}}\end{table}

We ablate the cardiac design at three levels: the full recipe across
pretraining objectives (Table~\ref{tab:designchecks}), its components and
staging on the primary configuration (Table~\ref{tab:components}), and the
scale channel versus the learned representation at readout
(Table~\ref{tab:scalerepmain}).
Table~\ref{tab:designchecks} compares the complete Point-MAE and Point-JEPA
backbones trained with and without the cardiac training recipe, using
the same frozen MLP protocol. The cardiac recipe combines regional target
selection, physical-scale conditioning, and cine alignment with staged
replay. The Point-MAE pair retains its coordinate-reconstruction objective
as an exposure-matched control, while the Point-JEPA pair compares native generic
pretraining with CardiacJEPA. 

Using the same frozen MLP protocol, CardiacJEPA achieves
EDV/ESV/EF MAEs of 29.96/29.84/10.14, compared with
89.36/113.18/25.87 for generic Point-JEPA. The coordinate-reconstruction
control also improves, but its errors remain higher, decreasing from
201.55/216.26/39.75 to 103.94/141.89/35.64. The cardiac design therefore
benefits both objectives, while aligning most strongly with the latent-prediction
objective it was designed for.

\begin{table}[t]\centering\small
\caption{\textbf{Ablation study on the cardiac training design.}
Cross-cohort EDV/ESV/EF MAE (mL/mL/pp), frozen MLP protocol on the primary
configuration. Top block: component variants under the
Table~\ref{tab:transfer} checkpoint. 
Bottom block: checkpoints taken at the end of each training stage from the same run.}
\label{tab:components}
\setlength{\tabcolsep}{4pt}
\resizebox{\linewidth}{!}{\begin{tabular}{llrrr}\toprule
\multicolumn{2}{l}{Variant} & EDV & ESV & EF\\\midrule
\multicolumn{2}{l}{\emph{Full recipe (regional targets, alignment, scale)}} & \textbf{29.96} & \textbf{29.84} & \textbf{10.14}\\\midrule
\multirow{4}{*}{Component} & Random targets & 34.75 & 31.16 & 10.92\\
 & No alignment & 36.40 & 46.07 & 14.67\\
 & Random targets, no alignment & 36.33 & 42.19 & 15.26\\
 & No scale conditioning & 44.48 & 45.50 & 13.61\\\midrule
\multirow{3}{*}{Stage end} & 1 (cine) & 31.14 & 30.93 & 11.21\\
 & 2 (+ anatomy) & 31.40 & 27.85 & 9.62\\
 & 3 (+ tissue) & 29.96 & 29.84 & 10.14\\
\bottomrule\end{tabular}}\end{table}

Table~\ref{tab:components} ablates the recipe components in the primary configuration.
The full-recipe reference uses the checkpoint reported in Table~\ref{tab:transfer}.
Each component contributes: removing scale conditioning raises EDV MAE
from 29.96 to 44.48, removing cine alignment raises it to 36.40, and
replacing regional with random targets raises it to 34.75, while the
full recipe achieves the lowest error. The features themselves also retain
physical-scale information (Table~\ref{tab:scalerepmain}): withholding
the explicit scale channel at readout changes CardiacJEPA little
(31.11 against 29.96 EDV MAE) but sharply increases Point-JEPA's error
(154.01 against 89.36), while radii alone yield an EDV MAE of 43.61
for every encoder.


\begin{table}[t]\centering\small
\caption{\textbf{Explicit scale channel and learned representation.}
Cross-cohort EDV/ESV/EF MAE (mL/mL/pp), frozen MLP protocol. Scale-only uses
the ED/ES physical radii and their cubic transforms; representation-only
withholds the explicit scale channel; excluded slots are zeroed.}
\label{tab:scalerepmain}
\setlength{\tabcolsep}{3.5pt}
\resizebox{\linewidth}{!}{\begin{tabular}{llrrr}\toprule
Encoder & Input & EDV & ESV & EF\\\midrule
CardiacJEPA & Combined & 29.96 & 29.84 & 10.14\\
 & Representation only & 31.11 & 31.16 & 10.26\\
 & Scale only & 43.61 & 44.66 & 13.66\\
\midrule
Point-JEPA & Combined & 89.36 & 113.18 & 25.87\\
 & Representation only & 154.01 & 163.45 & 33.04\\
 & Scale only & 43.61 & 44.66 & 13.66\\
\midrule
Point-MAE & Combined & 201.55 & 216.26 & 39.75\\
 & Representation only & 231.08 & 254.10 & 49.12\\
 & Scale only & 43.61 & 44.66 & 13.66\\
\bottomrule\end{tabular}}\end{table}

The lower block of Table~\ref{tab:components} reports the representations
at the end of each training stage: cine transfer remains within 1.5~mL
of the final model, and the final model achieves a better EDV result.
Staged replay therefore adds content without erasing earlier constraints.
Additional analyses, including paired patient intervals, 
per-condition results, and a fixed-parent source-introduction control, 
are provided in the supplementary material.

\section{Conclusion}
CardiacJEPA learns a transferable cardiac geometric representation from heterogeneous cardiac datasets. 
Its key technical contribution is a source-adaptive target selection strategy that 
uses dataset-specific anatomical and tissue labels to select masked patches within a shared JEPA prediction space. 
This allows differently annotated surfaces to contribute to a common encoder without requiring a unified label taxonomy 
or complete annotations for every patient. 
Physical-scale conditioning, cine alignment, and staged replay further support learning across cohorts. 
Its cross-cohort transfer, label-efficient adaptation, and partial-surface completion results demonstrate the spatial 
and functional utility of the learned representation. Validation on real clinical acquisitions is a next step.

\clearpage
{\small
\bibliographystyle{ieeenat_fullname}
\bibliography{references,contour_reconstruction_verified,cardiac_predictive_verified}

@article{villard2018surface,
  author = {Villard, Benjamin and Grau, Vicente and Zacur, Ernesto},
  title = {Surface Mesh Reconstruction from Cardiac {MRI} Contours},
  journal = {Journal of Imaging},
  volume = {4},
  number = {1},
  pages = {16},
  year = {2018},
  doi = {10.3390/jimaging4010016},
  url = {https://www.mdpi.com/2313-433X/4/1/16}
}

@article{banerjee2021reconstruction,
  author = {Banerjee, Abhirup and Camps, Juli{\`a} and Zacur, Ernesto and Andrews, Christopher M. and Rudy, Yoram and Choudhury, Robin P. and Rodriguez, Blanca and Grau, Vicente},
  title = {A completely automated pipeline for {3D} reconstruction of human heart from {2D} cine magnetic resonance slices},
  journal = {Philosophical Transactions of the Royal Society A},
  volume = {379},
  number = {2212},
  pages = {20200257},
  year = {2021},
  doi = {10.1098/rsta.2020.0257},
  url = {https://pubmed.ncbi.nlm.nih.gov/34689630/}
}

@inproceedings{xu2019ventricle,
  author = {Xu, Hao and Zacur, Ernesto and Schneider, J{\"u}rgen E. and Grau, Vicente},
  title = {Ventricle Surface Reconstruction from Cardiac {MR} Slices Using Deep Learning},
  booktitle = {Functional Imaging and Modeling of the Heart},
  series = {Lecture Notes in Computer Science},
  volume = {11504},
  pages = {342--351},
  year = {2019},
  publisher = {Springer},
  doi = {10.1007/978-3-030-21949-9_37},
  url = {https://doi.org/10.1007/978-3-030-21949-9_37}
}

@inproceedings{beetz2022meshunet,
  author = {Beetz, Marcel and Banerjee, Abhirup and Grau, Vicente},
  title = {Reconstructing {3D} Cardiac Anatomies from Misaligned Multi-View Magnetic Resonance Images with Mesh Deformation {U-Nets}},
  booktitle = {Proceedings of the First International Workshop on Geometric Deep Learning in Medical Image Analysis},
  series = {Proceedings of Machine Learning Research},
  volume = {194},
  pages = {3--14},
  year = {2022},
  publisher = {PMLR},
  url = {https://proceedings.mlr.press/v194/beetz22a.html}
}

@article{xiao2025slice2mesh,
  author = {Xiao, Jia and Zheng, Wen and Wang, Wenji and Xia, Qing and Yan, Zhennan and Guo, Qian and Wang, Xiao and Nie, Shaoping and Zhang, Shaoting},
  title = {{Slice2Mesh}: {3D} Surface Reconstruction From Sparse Slices of Images for the Left Ventricle},
  journal = {IEEE Transactions on Medical Imaging},
  volume = {44},
  number = {3},
  pages = {1541--1555},
  year = {2025},
  doi = {10.1109/TMI.2024.3514869},
  url = {https://pubmed.ncbi.nlm.nih.gov/40030525/}
}

@article{luo2026slicing,
  author = {Luo, Yihao and Sesia, Dario and Wang, Fanwen and Wu, Yinzhe and Ding, Wenhao and Hasan, Kamrul and Huang, Jiahao and Shi, Fadong and Shah, Anoop and Kaura, Amit and Mayet, Jamil and Yang, Guang and Yap, Choon Hwai},
  title = {Explicit differentiable slicing and global deformation for cardiac mesh reconstruction},
  journal = {Medical Image Analysis},
  volume = {111},
  pages = {103999},
  year = {2026},
  doi = {10.1016/j.media.2026.103999},
  url = {https://pubmed.ncbi.nlm.nih.gov/41818863/}
}

@inproceedings{ma2026heartformer,
  author = {Ma, Zhengda and Banerjee, Abhirup},
  title = {{HeartFormer}: Semantic-Aware Dual-Structure Transformers for {3D} Four-Chamber Cardiac Point Cloud Reconstruction},
  booktitle = {Medical Image Computing and Computer Assisted Intervention -- MICCAI 2026},
  year = {2026},
  publisher = {Springer Nature Switzerland},
  url = {https://papers.miccai.org/miccai-2026/0450-Paper0664.html}
}

@article{muffoletto2026nihc,
  author = {Muffoletto, Marica and Hermida, Uxio and Mauger, Charl{\`e}ne A. and Suinesiaputra, Avan and Xu, Yiyang and Burns, Richard and Pankewitz, Lisa and McCulloch, Andrew D. and Petersen, Steffen E. and Rueckert, Daniel and Young, Alistair A.},
  title = {Neural implicit heart coordinates: {3D} cardiac shape reconstruction from sparse segmentations},
  journal = {Medical Image Analysis},
  volume = {111},
  pages = {104052},
  year = {2026},
  doi = {10.1016/j.media.2026.104052},
  url = {https://pubmed.ncbi.nlm.nih.gov/41965169/}
}

@article{laumer2023heartmeshes,
  author = {Laumer, Fabian and Amrani, Mounir and Manduchi, Laura and Beuret, Ami and Rubi, Lena and Dubatovka, Alina and Matter, Christian M. and Buhmann, Joachim M.},
  title = {Weakly supervised inference of personalized heart meshes based on echocardiography videos},
  journal = {Medical Image Analysis},
  volume = {83},
  pages = {102653},
  year = {2023},
  doi = {10.1016/j.media.2022.102653},
  url = {https://pubmed.ncbi.nlm.nih.gov/36327655/}
}

@inproceedings{yu2025ultratwin,
  author = {Yu, Junxuan and Duan, Yaofei and Huang, Yuhao and Wang, Yu and Ling, Rongbo and Luo, Weihao and Zhang, Ang and Xu, Jingxian and Ni, Qiongying and Zhou, Yongsong and Li, Binghan and Dou, Haoran and Liu, Liping and Chu, Yanfen and Geng, Feng and Sheng, Zhe and Ding, Zhifeng and Zhang, Dingxin and Huang, Rui and Zhang, Yuhang and Xu, Xiaowei and Tan, Tao and Ni, Dong and Gou, Zhongshan and Yang, Xin},
  title = {{UltraTwin}: Towards Cardiac Anatomical Twin Generation from Multi-view {2D} Ultrasound},
  booktitle = {Medical Image Computing and Computer Assisted Intervention -- MICCAI 2025},
  pages = {608--617},
  year = {2025},
  publisher = {Springer Nature Switzerland},
  doi = {10.1007/978-3-032-05325-1_58},
  url = {https://papers.miccai.org/miccai-2025/0964-Paper0875.html}
}

@inproceedings{chen2026poseagnostic,
  author = {Chen, Zhurong and Chen, Jinhua and Zhuo, Wei and Xue, Wufeng and Ni, Dong},
  title = {{3D} Heart Reconstruction from Sparse Pose-Agnostic {2D} Echocardiographic Slices},
  booktitle = {Simplifying Medical Ultrasound -- ASMUS 2025},
  series = {Lecture Notes in Computer Science},
  volume = {16165},
  pages = {33--42},
  year = {2026},
  publisher = {Springer Nature Switzerland},
  doi = {10.1007/978-3-032-06329-8_4},
  url = {https://link.springer.com/chapter/10.1007/978-3-032-06329-8_4}
}

@article{shen2025cardiacfield,
  author = {Shen, Chengkang and Zhu, Hao and Zhou, You and Liu, Yu and Yi, Si and Dong, Lili and Zhao, Weipeng and Brady, David J. and Cao, Xun and Ma, Zhan and Lin, Yi},
  title = {{CardiacField}: computational echocardiography for automated heart function estimation using two-dimensional echocardiography probes},
  journal = {European Heart Journal -- Digital Health},
  volume = {6},
  number = {1},
  pages = {137--146},
  year = {2025},
  doi = {10.1093/ehjdh/ztae072},
  url = {https://academic.oup.com/ehjdh/article/6/1/137/7774032}
}

@inproceedings{qi2017pointnet,
  title={Pointnet: Deep learning on point sets for 3d classification and segmentation},
  author={Qi, Charles R and Su, Hao and Mo, Kaichun and Guibas, Leonidas J},
  booktitle={Proceedings of the IEEE conference on computer vision and pattern recognition},
  pages={652--660},
  year={2017}
}

@inproceedings{qi2017pointnetplusplus,
  title={Pointnet++: Deep hierarchical feature learning on point sets in a metric space},
  author={Qi, Charles Ruizhongtai and Yi, Li and Su, Hao and Guibas, Leonidas},
  journal={Advances in neural information processing systems},
  volume={30},
  year={2017}
}

@inproceedings{zhao2021pointtransformer,
  title={Point transformer},
  author={Zhao, Hengshuang and Jiang, Li and Jia, Jiaya and Torr, Philip HS and Koltun, Vladlen},
  booktitle={Proceedings of the IEEE/CVF international conference on computer vision},
  pages={16259--16268},
  year={2021}
}

@inproceedings{pang2022pointmae,
author="Pang, Yatian
and Wang, Wenxiao
and Tay, Francis E. H.
and Liu, Wei
and Tian, Yonghong
and Yuan, Li",
editor="Avidan, Shai
and Brostow, Gabriel
and Ciss{\'e}, Moustapha
and Farinella, Giovanni Maria
and Hassner, Tal",
title="Masked Autoencoders for Point Cloud Self-supervised Learning",
booktitle="Computer Vision -- ECCV 2022",
year="2022",
publisher="Springer Nature Switzerland",
address="Cham",
pages="604--621",
isbn="978-3-031-20086-1"
}

@article{saito2025pointjepa,
  title={Point-jepa: A joint embedding predictive architecture for self-supervised learning on point cloud},
  author={Saito, Ayumu and Kudeshia, Prachi and Poovvancheri, Jiju},
  booktitle={2025 IEEE/CVF Winter Conference on Applications of Computer Vision (WACV)},
  pages={7348--7357},
  year={2025},
  organization={IEEE}
}

@article{liu2026cinemesh,
  title={Cinemesh4d: Personalized 4d whole heart reconstruction from sparse cine mri},
  author={Liu, Xiaoyue and Yuan, Xiaohan and Chan, Mark Y and Sia, Ching-Hui and Li, Lei},
  booktitle={International Conference on Medical Image Computing and Computer-Assisted Intervention},
  pages={443--453},
  year={2026},
  organization={Springer}
}

@article{liu2026echo4dir,
  title={Echo4DIR: 4D Implicit Heart Reconstruction from 2D Echocardiography Videos},
  author={Liu, Yanan and Li, Qinya and Zhang, Hao and He, Kangjian and Yang, Xuan and Li, Hao and Xu, Dan and Li, Lei},
  booktitle={International Conference on Medical Image Computing and Computer-Assisted Intervention},
  pages={517--526},
  year={2026},
  organization={Springer}
}

@article{bernard2018acdc,
  title={Deep learning techniques for automatic MRI cardiac multi-structures segmentation and diagnosis: is the problem solved?},
  author={Bernard, Olivier and Lalande, Alain and Zotti, Clement and Cervenansky, Frederick and Yang, Xin and Heng, Pheng-Ann and Cetin, Irem and Lekadir, Karim and Camara, Oscar and Ballester, Miguel Angel Gonzalez and others},
  journal={IEEE transactions on medical imaging},
  volume={37},
  number={11},
  pages={2514--2525},
  year={2018},
  publisher={ieee}
}

@article{campello2021mnms,
  title={Multi-centre, multi-vendor and multi-disease cardiac segmentation: the M\&Ms challenge},
  author={Campello, Victor M and Gkontra, Polyxeni and Izquierdo, Cristian and Martin-Isla, Carlos and Sojoudi, Alireza and Full, Peter M and Maier-Hein, Klaus and Zhang, Yao and He, Zhiqiang and Ma, Jun and others},
  journal={IEEE Transactions on Medical Imaging},
  volume={40},
  number={12},
  pages={3543--3554},
  year={2021},
  publisher={IEEE}
}

@article{beetz2023completion,
  title={Multi-class point cloud completion networks for 3D cardiac anatomy reconstruction from cine magnetic resonance images},
  author={Beetz, Marcel and Banerjee, Abhirup and Ossenberg-Engels, Julius and Grau, Vicente},
  journal={Medical image analysis},
  volume={90},
  pages={102975},
  year={2023},
  publisher={Elsevier}
}

@article{vesal2021adapteverywhere,
  title={Adapt everywhere: unsupervised adaptation of point-clouds and entropy minimization for multi-modal cardiac image segmentation},
  author={Vesal, Sulaiman and Gu, Mingxuan and Kosti, Ronak and Maier, Andreas and Ravikumar, Nishant},
  journal={IEEE Transactions on Medical Imaging},
  volume={40},
  number={7},
  pages={1838--1851},
  year={2021},
  publisher={IEEE}
}

@article{jacob2025cmrfoundation,
  title={Towards a cardiovascular magnetic resonance foundation model for multi-task cardiac image analysis},
  author={Jacob, Athira J and Borgohain, Indraneel and Chitiboi, Teodora and Sharma, Puneet and Comaniciu, Dorin and Rueckert, Daniel},
  journal={Journal of Cardiovascular Magnetic Resonance},
  volume={27},
  number={2},
  pages={101967},
  year={2025},
  publisher={Elsevier}
}

@article{zhang2025vita,
  title={Towards cardiac MRI foundation models: comprehensive visual-tabular representations for whole-heart assessment and beyond},
  author={Zhang, Yundi and Hager, Paul and Liu, Che and Shit, Suprosanna and Chen, Chen and Rueckert, Daniel and Pan, Jiazhen},
  journal={Medical Image Analysis},
  pages={103756},
  year={2025},
  publisher={Elsevier}
}

@article{zhuang2019mmwhs,
  title={Evaluation of algorithms for multi-modality whole heart segmentation: an open-access grand challenge},
  author={Zhuang, Xiahai and Li, Lei and Payer, Christian and {\v{S}}tern, Darko and Urschler, Martin and Heinrich, Mattias P and Oster, Julien and Wang, Chunliang and Smedby, {\"O}rjan and Bian, Cheng and others},
  journal={Medical image analysis},
  volume={58},
  pages={101537},
  year={2019},
  publisher={Elsevier}
}

@article{lalande2022emidec,
  title={Deep learning methods for automatic evaluation of delayed enhancement-MRI. The results of the EMIDEC challenge},
  author={Lalande, Alain and Chen, Zhihao and Pommier, Thibaut and Decourselle, Thomas and Qayyum, Abdul and Salomon, Michel and Ginhac, Dominique and Skandarani, Youssef and Boucher, Arnaud and Brahim, Khawla and others},
  journal={Medical Image Analysis},
  volume={79},
  pages={102428},
  year={2022},
  publisher={Elsevier}
}

@article{zhuang2023myops,
  title={MyoPS: A benchmark of myocardial pathology segmentation combining three-sequence cardiac magnetic resonance images},
  author={Li, Lei and Wu, Fuping and Wang, Sihan and Luo, Xinzhe and Mart{\'\i}n-Isla, Carlos and Zhai, Shuwei and Zhang, Jianpeng and Liu, Yanfei and Zhang, Zhen and Ankenbrand, Markus J and others},
  journal={Medical Image Analysis},
  volume={87},
  pages={102808},
  year={2023},
  publisher={Elsevier}
}

@inproceedings{zhang2022pointm2ae,
  title={Point-m2ae: multi-scale masked autoencoders for hierarchical point cloud pre-training},
  author={Zhang, Renrui and Guo, Ziyu and Gao, Peng and Fang, Rongyao and Zhao, Bin and Wang, Dong and Qiao, Yu and Li, Hongsheng},
  journal={Advances in neural information processing systems},
  volume={35},
  pages={27061--27074},
  year={2022}
}

@inproceedings{yu2022pointbert,
  title={Point-bert: Pre-training 3d point cloud transformers with masked point modeling},
  author={Yu, Xumin and Tang, Lulu and Rao, Yongming and Huang, Tiejun and Zhou, Jie and Lu, Jiwen},
  booktitle={2022 IEEE/CVF Conference on Computer Vision and Pattern Recognition (CVPR)},
  pages={19291--19300},
  year={2022},
  organization={IEEE}
}

@inproceedings{yuan2018pcn,
  title={Pcn: Point completion network},
  author={Yuan, Wentao and Khot, Tejas and Held, David and Mertz, Christoph and Hebert, Martial},
  booktitle={2018 international conference on 3D vision (3DV)},
  pages={728--737},
  year={2018},
  organization={IEEE}
}

@inproceedings{yu2021pointr,
  title={Pointr: Diverse point cloud completion with geometry-aware transformers},
  author={Yu, Xumin and Rao, Yongming and Wang, Ziyi and Liu, Zuyan and Lu, Jiwen and Zhou, Jie},
  booktitle={Proceedings of the IEEE/CVF international conference on computer vision},
  pages={12498--12507},
  year={2021}
}

@inproceedings{xiang2021snowflake,
  title={Snowflakenet: Point cloud completion by snowflake point deconvolution with skip-transformer},
  author={Xiang, Peng and Wen, Xin and Liu, Yu-Shen and Cao, Yan-Pei and Wan, Pengfei and Zheng, Wen and Han, Zhizhong},
  booktitle={2021 IEEE/CVF international conference on computer vision (ICCV)},
  pages={5479--5489},
  year={2021},
  organization={IEEE}
}

@inproceedings{zhou2022seedformer,
  title={Seedformer: Patch seeds based point cloud completion with upsample transformer},
  author={Zhou, Haoran and Cao, Yun and Chu, Wenqing and Zhu, Junwei and Lu, Tong and Tai, Ying and Wang, Chengjie},
  booktitle={European conference on computer vision},
  pages={416--432},
  year={2022},
  organization={Springer}
}

@article{zhou2021modelsgenesis,
  title={Models genesis},
  author={Zhou, Zongwei and Sodha, Vatsal and Pang, Jiaxuan and Gotway, Michael B and Liang, Jianming},
  journal={Medical image analysis},
  volume={67},
  pages={101840},
  year={2021},
  publisher={Elsevier}
}

@inproceedings{wu2024voco,
  title={Voco: A simple-yet-effective volume contrastive learning framework for 3d medical image analysis},
  author={Wu, Linshan and Zhuang, Jiaxin and Chen, Hao},
  booktitle={2024 IEEE/CVF Conference on Computer Vision and Pattern Recognition (CVPR)},
  pages={22873--22882},
  year={2024},
  organization={IEEE}
}

@article{ganin2016dann,
  title={Domain-adversarial training of neural networks},
  author={Ganin, Yaroslav and Ustinova, Evgeniya and Ajakan, Hana and Germain, Pascal and Larochelle, Hugo and Laviolette, Fran{\c{c}}ois and March, Mario and Lempitsky, Victor},
  journal={Journal of machine learning research},
  volume={17},
  number={59},
  pages={1--35},
  year={2016}
}

@article{chartsias2019sdnet,
  title={Disentangled representation learning in cardiac image analysis},
  author={Chartsias, Agisilaos and Joyce, Thomas and Papanastasiou, Giorgos and Semple, Scott and Williams, Michelle and Newby, David E and Dharmakumar, Rohan and Tsaftaris, Sotirios A},
  journal={Medical image analysis},
  volume={58},
  pages={101535},
  year={2019},
  publisher={Elsevier}
}

@inproceedings{lu2022udavae,
  title={Unsupervised domain adaptation for cardiac segmentation: Towards structure mutual information maximization},
  author={Lu, Changjie and Zheng, Shen and Gupta, Gaurav},
  booktitle={2022 IEEE/CVF Conference on Computer Vision and Pattern Recognition Workshops (CVPRW)},
  pages={2587--2596},
  year={2022},
  organization={IEEE}
}

@article{cui2026jepaanything,
  title={JEPA-Anything: Learning Predictive Models across Different Worlds},
  author={Cui, Taoyong and Wang, Zhongyao and Xu, Xinyue and Liu, Weiyang and Yu, Zhaochen and Zhang, Yuying and Gao, Qiang and Yang, Mengyue and Ouyang, Wanli and Heng, Pheng Ann and others},
  journal={arXiv preprint arXiv:2609.20800},
  year={2026}
}

@article{christensen2024echoclip,
  title={Vision--language foundation model for echocardiogram interpretation},
  author={Christensen, Matthew and Vukadinovic, Milos and Yuan, Neal and Ouyang, David},
  journal={Nature Medicine},
  volume={30},
  number={5},
  pages={1481--1488},
  year={2024},
  publisher={Nature Publishing Group US, New York}
}

@inproceedings{zhang2025medpu,
  title={Med-PU: Point Cloud Upsampling for High-Fidelity 3D Medical Shape Reconstruction},
  author={Zhang, Tongxu and Wang, Bei},
  booktitle={2025 IEEE International Conference on Bioinformatics and Biomedicine (BIBM)},
  pages={5783--5788},
  year={2025},
  organization={IEEE}
}

@inproceedings{iijima2026echopose,
  author       = {Lucas Iijima and
                  Yihao Luo and
                  Dario Sesia and
                  Amit Kaura and
                  Jamil Mayet and
                  Choon Hwai Yap},
  title        = {EchoPOSE: 6D Pose Estimation of Sparse Echocardiograms for Left-Ventricular
                  3D Shape Reconstruction},
  booktitle    = {{IEEE/CVF} Conference on Computer Vision and Pattern Recognition,
                  {CVPR} 2026, Denver, CO, USA, June 3-7, 2026},
  pages        = {22753--22762},
  publisher    = {Computer Vision Foundation},
  year         = {2026},
  url          = {https://openaccess.thecvf.com/content/CVPR2026/html/Iijima\_EchoPOSE\_6D\_Pose\_Estimation\_of\_Sparse\_Echocardiograms\_for\_Left-Ventricular\_3D\_CVPR\_2026\_paper.html},
  bibsource    = {dblp computer science bibliography, https://dblp.org}
}

@inproceedings{jacob2026mrjepa,
  title={MR-JEPA: A general purpose video foundation model for cardiac MRI},
  author={Jacob, Athira J. and Sharma, Puneet and Comaniciu, Dorin and Rueckert, Daniel},
  booktitle={Medical Image Computing and Computer Assisted Intervention -- MICCAI 2026 Workshops and Challenges (STACOM)},
  series={LNCS 17267},
  year={2026},
  publisher={Springer Nature Switzerland}
}

@inproceedings{yue2025echoworld,
  title={EchoWorld: Learning motion-aware world models for echocardiography probe guidance},
  author={Yue, Yang and Wang, Yulin and Jiang, Haojun and Liu, Pan and Song, Shiji and Huang, Gao},
  booktitle={Proceedings of the IEEE/CVF Conference on Computer Vision and Pattern Recognition (CVPR)},
  pages={25993--26003},
  year={2025}
}

@inproceedings{gao2026mass,
  title={Learning generalizable 3D medical image representations from mask-guided self-supervision},
  author={Gao, Yunhe and Zhang, Yabin and Wang, Chong and Liu, Jiaming and Varma, Maya and Delbrouck, Jean-Benoit and Chaudhari, Akshay and Langlotz, Curtis},
  booktitle={Proceedings of the IEEE/CVF Conference on Computer Vision and Pattern Recognition (CVPR)},
  pages={13744--13754},
  year={2026}
}

@inproceedings{chen2026vecheart,
  title={VecHeart: Holistic four-chamber cardiac anatomy modeling via hybrid VecSets},
  author={Chen, Yihong and Fua, Pascal},
  booktitle={Medical Image Computing and Computer Assisted Intervention -- MICCAI 2026},
  year={2026}
}

@inproceedings{zhang2025survey,
  title={A survey of medical point cloud shape learning: Registration, reconstruction and variation},
  author={Zhang, Tongxu and Liang, Zhiming and Wang, Bei},
  booktitle={2025 IEEE International Conference on Bioinformatics and Biomedicine (BIBM)},
  pages={5777--5782},
  year={2025},
  organization={IEEE}
}
}

\clearpage


\section*{Supplementary material}

# CardiacJEPA: Supplementary Material


Tongxu Zhang[1,2,3]  Songze Zhang[1,2]  Jingyi Lyu[1,2]  Caizhi Liao[3]  Hongjian Shi[1]

[1]Guangdong Provincial Key Laboratory of Interdisciplinary Research and Application for Data Science, Beijing Normal-Hong Kong Baptist University
[2]Hong Kong Baptist University  [3]Shenzhen University of Advanced Technology


This supplement supports the main evidence chain: heterogeneous cardiac surfaces define one predictive task; the learned representation transfers across cohorts and limited labels; and completion with a fixed functional predictor evaluates the spatial utility of that prior. Each section covers one part of this chain:

- Section 1 details the training construction: regional target selection, the shared latent objective, the distinct roles of scale and alignment, the staged source schedule with its fixed loss weights, and evaluation conventions.
- Section 2 reports cross-cohort transfer and label efficiency: matched-head uncertainty, complete-encoder few-shot curves with paired intervals, latent neighbourhood structure, and encoder-seed replication.
- Section 3 analyses the training design: recipe transfer to Point-MAE and predictive Point Transformer backbones, paired component effects, and fixed-budget source-introduction controls.
- Section 4 probes what the shared representation retains from heterogeneous annotations: disease-population classification, whole-heart structural volumes, and tissue-lesion content at each training stage.
- Section 5 specifies the completion protocols: the shared decoder, cap-occlusion and sparse-contour benchmarks, and the fixed functional readout after completion.
- Section 6 discusses design interactions, the frequency bias of latent prediction, and evaluation scope.

## 1. Constructing a Shared Cardiac Prediction Task

CardiacJEPA adapts the prediction targets to each cohort while sharing the tokenizer, encoders, predictor, and latent space. This section makes the construction explicit: which labels select targets, what the network predicts, and how successive sources constrain the same representation.

### 1.1. Regional labels define where to predict

Image affines map segmentation boundaries to physical coordinates. Cine surfaces retain 2,048 stored points; whole-heart and tissue surfaces retain approximately 4,096. The surface is centred and normalized by its physical radius, which is retained separately. ED and ES of a patient always belong to the same split. The cine cohort contains 766 patients, with 415/84/267 in training/validation/test.

Farthest-point sampling selects 64 patch centres; each groups its 32 nearest points. A shared tokenizer maps relative patch coordinates to $D$-dimensional tokens. Regional labels are associated with centres for target selection. They do not enter the token features. The target budget is 13 of the 64 tokens. For the regions present in a case, the sampler allocates a balanced quota, samples available centres within each region, and fills any remaining quota from unused centres. Pathology targets prioritize present lesion types before filling from non-lesion patches. Table 1 shows how different label vocabularies define compatible prediction tasks.

Table 1. **Source-specific annotations, shared prediction space.** Labels guide target selection. Every row predicts self-distilled patch features with the same network and Smooth-L1 objective.

| Source family | Available regional content | Predictive target construction |
| --- | --- | --- |
| Cine: ACDC, M&Ms, M&Ms-2 | LV cavity, RV cavity, myocardium; ED/ES states | Balance target centres across ventricular structures present in the sample. |
| Whole-heart: MM-WHS CT/MR | Chambers, myocardium, ascending aorta, pulmonary artery | Balance targets across available whole-heart structures. |
| Tissue: EMIDEC | Myocardium, scar, no-reflow | Prioritize lesion-bearing patches, then fill the fixed target quota. |
| Tissue: MyoPS | Myocardium, scar, edema | Prioritize available tissue-lesion categories using the same quota rule. |

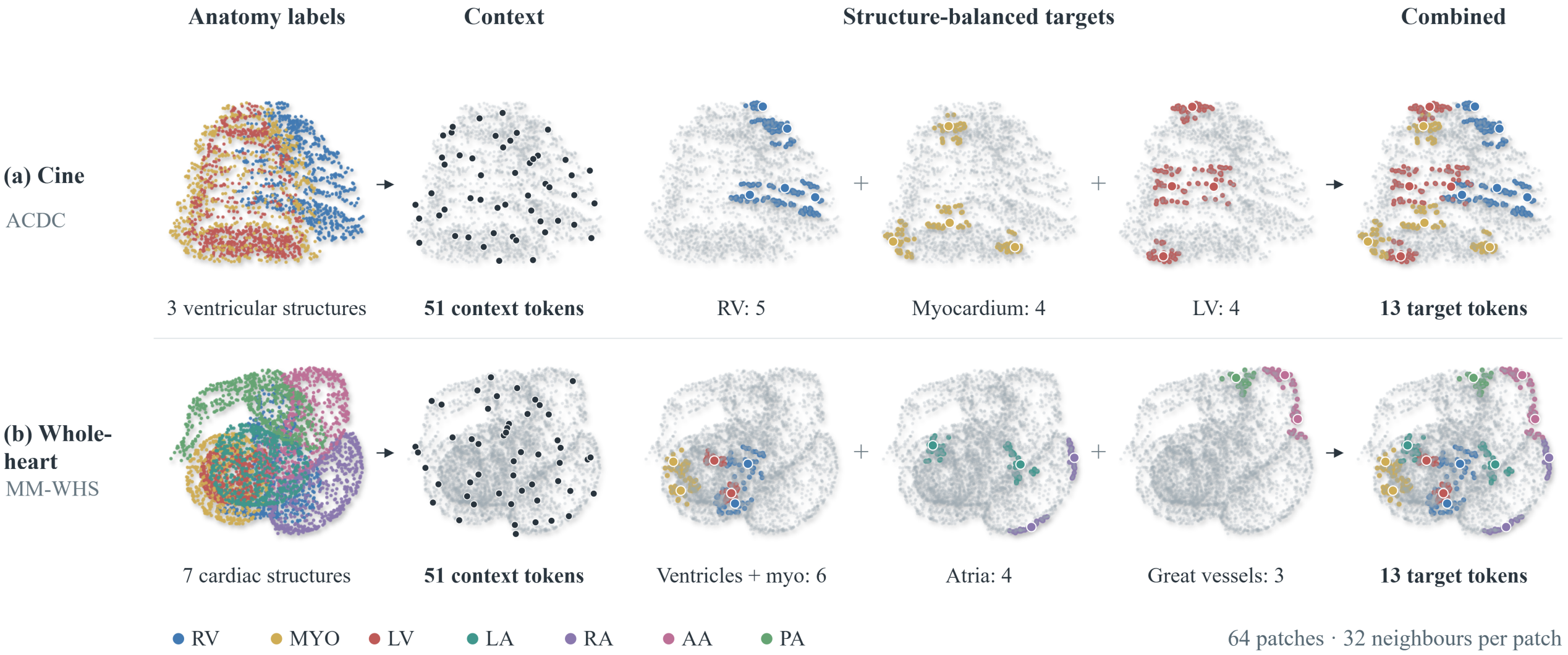


Figure 1. **Structured target selection on actual cardiac surfaces.** The same geometric patch construction is used for ventricular and whole-heart anatomy. Available labels select prediction targets among the patch centres; they are not input channels. The figure displays the executed 64-centre, 32-neighbour, 13-target construction on real data: differently annotated sources thereby drive one shared prediction task.

## 1.2. Learned features define what to predict

The online encoder processes visible tokens. The full-input target encoder provides features at the withheld locations, with stopped gradients. A six-block predictor estimates these target features from visible context and target positions. Both encoders use the complete twelve-block Point-JEPA architecture. The target encoder and its scale embedding follow the Point-JEPA EMA schedule. Tokenization and positional embeddings are shared.

This construction gives differently annotated sources the same output space. For a target set $M_i$, each source minimizes

$$\mathcal{L}_{sp}(X_i) = \frac{1}{|M_i|} \sum_{g \in M_i} \rho\big(\hat{h}_{ig}, \mathrm{sg}[h_{ig}^{+}]\big), \tag{1}$$

where $\rho$ is Smooth-L1. A chamber label and a lesion label select different locations but supervise the same type of feature prediction. Disease classes and imaging-biomarker values are downstream labels. The completion benchmark evaluates recovery of physically withheld surface regions using the learned representation.

## 1.3. Scale and alignment have distinct roles

The geometric tokenizer operates on unit-radius coordinates. A log-radius MLP, $g_\theta(a) = \mathrm{MLP}(\log(a/100))$, preserves the physical radius in mm, retaining information relevant to ventricular volume. Cine alignment instead acts on pooled online content features before scale is added. It matches mean and standard deviation among cine cohorts with shared ventricular and phase conventions. Whole-heart and tissue-annotated sources add complementary content through their targets and replay; their moments remain free to differ from the cine distributions.

## 1.4. Source order and continual exposure

The three stages change available prediction tasks, rather than the network or identity of $z_{card}$. Stage 2 combines a

cine batch and an anatomy batch at each update. Stage 3 retains both and alternates the two tissue cohorts. All source losses are expectations of the same $\mathcal{L}_{sp}$: $\mathcal{L}_{anat}$ and $\mathcal{L}_{tissue}$ denote the whole-heart anatomy and tissue terms, and $\mathcal{L}_{EMIDEC}$, $\mathcal{L}_{MyoPS}$ the two tissue loaders below:

$$
\begin{aligned}
\mathcal{L}_{S1} &= \mathcal{L}_{cine} + .05\mathcal{L}_{dom}, \\
\mathcal{L}_{S2} &= \mathcal{L}_{cine} + .05\mathcal{L}_{dom} + .50\mathcal{L}_{anat}, \\
\mathcal{L}_{S3} &= \mathcal{L}_{cine} + .05\mathcal{L}_{dom} \\
&\quad + .25\mathcal{L}_{anat} + .50\mathcal{L}_{tissue}.
\end{aligned}
\tag{2}
$$

The executed final model sets the auxiliary ED–ES predictor weight to zero. Cine sampling balances its three cohorts. Static anatomy/tissue patients are not assigned artificial ED/ES pairs.

**Fixed loss weights.** The stage coefficients are fixed protocol hyperparameters, not tuned quantities. Cine prediction anchors all stages at unit weight. Newly introduced sources receive weight .50, which drops to .25 when the anatomy source transitions to its Stage 3 replay role; the tissue source receives .50 when introduced. The .05 alignment coefficient controls an auxiliary feature-statistics penalty. Each predictive source loss is averaged over its batch, target tokens, and feature dimensions, so the coefficients specify relative loss weights. Small static loaders cycle within cine-driven epochs, and validation selects checkpoints under this fixed objective. Because the tissue loaders alternate, the expected static contribution over two successive Stage 3 updates is

$$
\mathcal{L}_{static} = .25\mathcal{L}_{anat} + .25\mathcal{L}_{EMIDEC} + .25\mathcal{L}_{MyoPS}. \tag{3}
$$

The final static cohorts therefore carry equal expected coefficients while cine remains the anchor.

Table 2. **Which evidence remains active at each stage.** All stages update the shared cardiac encoder; the cine alignment regularizer keeps weight 0.05 throughout.

| Stage | Epochs | Active predictive evidence | Source loss weights |
| --- | --- | --- | --- |
| 1 | 100 | Three cine cohorts + cine alignment | cine 1.00 |
| 2 | 50 | Cine + whole-heart anatomy | cine 1.00, anatomy 0.50 |
| 3 | 30 | Cine + whole-heart anatomy + myocardial tissue | cine 1.00, anatomy 0.25, tissue 0.50 |

The main text reports the stage-end transfer of the executed run; the near-stable cine transfer across stages indicates that the later sources add content without erasing it.

## 1.5. Evaluation conventions

All observations of one patient remain in one split. Frozen transfer uses source-training patients to fit the prediction head and target-test patients to evaluate it. Label-efficient adaptation uses matched patient subsets and updates the online encoder and prediction head jointly. Physical radii are available to every model through the same downstream interface.

Patient bootstrap couples ED and ES and repeated source directions. Intervals condition on the fitted encoders. EDV and ESV are in mL, EF in percentage points, and all geometry distances are measured on point surfaces.

# 2. Cross-Cohort Transfer and Label Efficiency

This section quantifies how much of the frozen representation is reusable: how much transfers across cine cohorts, how much survives label scarcity, and how repeatable both are across encoder seeds. The transfer experiment measures whether a head fitted in one cohort can reuse the representation in another. The target cohort's training patients participate in multi-source pretraining; target-test patients remain held out. The six directions pair every source cohort with each other target cohort. Within-cohort evaluation fits and tests within the same cohort's fixed split.

PointNet, PointNet++, and Point Transformer use complete supervised encoders. Point-MAE, Point-JEPA, and CardiacJEPA use complete self-supervised encoders. The supervised encoders use cine function labels during training. SSL pretraining uses surfaces and the annotations required by its training recipe.

## 2.1. Matched prediction heads

Each patient is represented by ED, ES, and ES-minus-ED features, together with the same physical radii and cubic radii. Source-training data determine feature standardization. Ridge uses a fixed regularization coefficient; the two-layer MLP uses the same hidden capacity and three downstream seeds for every encoder. Source–target directions receive equal weight.

Table 3. **Full-encoder cross-cohort MLP uncertainty.** Patient-level 95% bootstrap intervals for the main transfer protocol. Each cell is MAE [95% CI], averaged across three head seeds and six directions. The supervised encoders used target-cohort training labels. Bold marks the lowest endpoint error; underline marks the second lowest.

| Encoder | EDV (mL) | ESV (mL) | EF (pp) |
| --- | --- | --- | --- |
| PointNet [6] | 94.05 [65.50, 128.68] | 70.06 [49.36, 96.30] | 20.90 [15.28, 27.37] |
| PointNet++ [7] | 38.67 [32.97, 45.11] | 33.88 [29.58, 38.72] | **8.94 [7.88, 10.18]** |
| Point Transformer [9] | 36.98 [30.47, 44.56] | 33.79 [29.25, 39.11] | 9.26 [8.29, 10.24] |
| Point-MAE [5] | 201.55 [188.44, 213.61] | 216.26 [204.20, 227.51] | 39.75 [36.73, 42.62] |
| Point-JEPA [8] | 89.36 [81.95, 96.24] | 113.18 [104.24, 123.25] | 25.87 [24.34, 27.39] |
| CardiacJEPA | **29.96 [26.18, 33.94]** | **29.84 [27.08, 32.82]** | 10.14 [8.77, 11.54] |

## 2.2. Complete-network label-efficient adaptation

The full public Point-MAE and Point-JEPA and CardiacJEPA encoders are pretrained with the same 100/50/30 source schedule. Each selects its pretraining checkpoint on its validation objective. Downstream fits share the same labelled-patient subsets, 50-epoch budget, supervision, common prediction head, and physical radii. The CardiacJEPA fit updates its online encoder. The curve evaluates label-efficient adaptation on the joint cine pool; frozen source-to-target head transfer is a separate task.

Table 4. **Label-efficient adaptation of complete encoders.** Mean±SD over three downstream seeds. All fits use 50 epochs and the same 267 test patients. EDV/ESV in mL; EF in percentage points. Bold marks the lowest MAE per label budget; underline marks the second lowest.

| Labels | Encoder | EDV | ESV | EF |
| --- | --- | --- | --- | --- |
| 5% | Point-MAE [5] | <u>49.26±3.22</u> | 42.49±3.94 | 12.68±0.39 |
| 5% | Point-JEPA [8] | 49.65±4.92 | <u>42.21±5.12</u> | **12.20±0.83** |
| 5% | CardiacJEPA | **47.56±1.10** | **41.33±2.94** | <u>12.27±0.82</u> |
| 10% | Point-MAE [5] | <u>46.33±1.57</u> | <u>37.37±0.61</u> | <u>11.25±0.32</u> |
| 10% | Point-JEPA [8] | 47.05±1.94 | 38.42±0.84 | **11.19±0.34** |
| 10% | CardiacJEPA | **44.96±1.54** | **37.23±2.01** | 11.46±0.40 |
| 25% | Point-MAE [5] | <u>41.33±1.75</u> | <u>35.99±1.36</u> | <u>10.83±0.18</u> |
| 25% | Point-JEPA [8] | 42.79±1.70 | 37.51±3.06 | 10.81±0.46 |
| 25% | CardiacJEPA | **35.74±1.84** | **31.39±0.54** | **10.31±0.11** |
| 100% | Point-MAE [5] | <u>34.78±1.23</u> | <u>29.41±0.74</u> | **9.13±0.18** |
| 100% | Point-JEPA [8] | 37.46±0.64 | 32.52±1.18 | 10.09±0.18 |
| 100% | CardiacJEPA | **31.78±1.55** | **28.51±1.11** | <u>9.73±0.23</u> |

## 2.3. Latent neighbourhood structure

Figure 1(b) of the main text visualizes the cine latent space; here we quantify it. The 415 training patients form the gallery (830 ED/ES surfaces); each test surface retrieves its 15 cosine-nearest neighbours in the 384-dimensional feature space, and a majority vote predicts its source cohort. Features are standardized on the training patients and L2-normalized; no radius, disease, or anatomy labels are attached. The balanced accuracy averages ED/ES correctness per patient, then equally over the three cohorts (267 test patients; chance: 33.3%). Metrics are computed in the 384-dimensional space on the held-out test patients. All values remain above chance, and lower values indicate stronger domain invariance.

Table 5. **Paired patient uncertainty for complete-encoder adaptation.** CardiacJEPA minus comparator MAE; 95% CI from 5,000 patient resamples stratified by cohort, using mean-seed patient errors. Bold marks paired differences whose interval excludes zero.

| Labels | Comparator | $\Delta$EDV | $\Delta$ESV | $\Delta$EF |
| --- | --- | --- | --- | --- |
| 5% | Point-JEPA | **-2.08 [-2.88, -1.27]** | **-0.88 [-1.52, -0.22]** | 0.06 [-0.12, 0.26] |
| 5% | Point-MAE | **-1.70 [-3.08, -0.35]** | **-1.16 [-2.26, -0.05]** | **-0.41 [-0.81, -0.02]** |
| 10% | Point-JEPA | **-2.09 [-3.19, -1.03]** | **-1.19 [-2.14, -0.25]** | 0.27 [0.00, 0.53] |
| 10% | Point-MAE | -1.38 [-3.00, 0.35] | -0.14 [-1.56, 1.24] | 0.21 [-0.20, 0.61] |
| 25% | Point-JEPA | **-7.05 [-8.73, -5.51]** | **-6.12 [-7.94, -4.43]** | **-0.50 [-0.88, -0.13]** |
| 25% | Point-MAE | **-5.60 [-7.85, -3.33]** | **-4.60 [-6.92, -2.47]** | -0.52 [-1.06, 0.00] |
| 100% | Point-JEPA | **-5.67 [-7.97, -3.59]** | **-4.01 [-6.25, -1.85]** | -0.36 [-0.76, 0.01] |
| 100% | Point-MAE | **-2.99 [-5.63, -0.43]** | -0.90 [-3.51, 1.62] | 0.60 [-0.01, 1.23] |

Table 6. **Cohort predictability in local neighbourhoods.** 15-NN balanced accuracy (%) with patient-bootstrap 95% CI (seed 2026). Bold marks the strongest domain mixing; underline marks the second.

| Representation | 15-NN acc. | 95% CI |
| --- | --- | --- |
| Point-MAE | 99.75 | [99.26, 100.00] |
| Point-JEPA | 90.82 | [88.63, 92.88] |
| CardiacJEPA w/o alignment | <u>74.24</u> | [65.26, 82.49] |
| CardiacJEPA | **70.23** | [61.97, 78.42] |

**Domain-invariant latent structure.** CardiacJEPA's local neighbourhoods separate the cohorts least (70.2%), well below Point-JEPA (90.8%) and Point-MAE (99.7%): low cohort separability directly reflects domain-invariant feature learning across acquisition centres, and it accompanies CardiacJEPA's best cross-cohort transfer. A matched three-seed comparison attributes the mixing to the full cardiac recipe: with or without the alignment term (77.79±6.66% versus 76.17±5.67%, paired difference -1.63 pp [-6.29, +3.49]) the neighbourhoods stay far below the generic encoders. The alignment term's own contribution is established on the transfer endpoints, where removing it raises cross-cohort EDV, ESV, and EF errors with paired intervals excluding zero (Table 12 and the main-text component ablation).

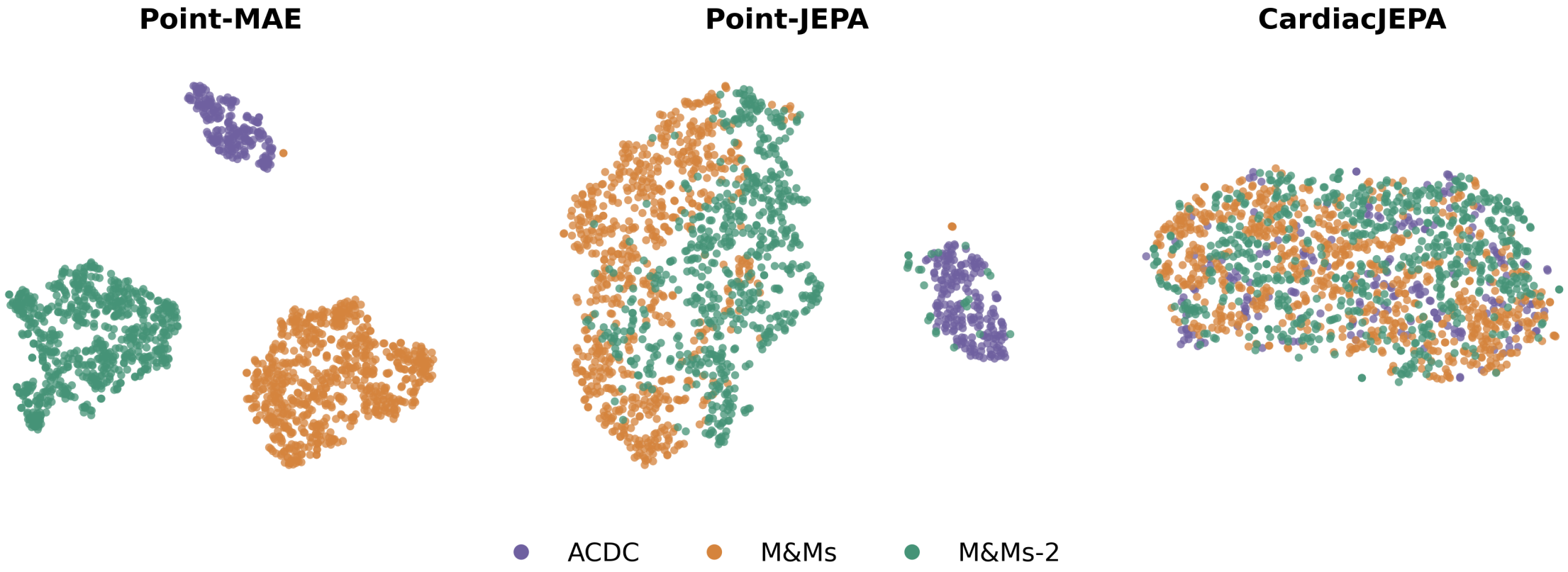


Figure 2. **Measured cine latent neighbourhoods.** Full-pool t-SNE of the frozen 384-dimensional features over all 1,532 ED/ES surfaces (StandardScaler, PCA-50, Euclidean t-SNE), coloured by source cohort. Point-MAE separates the cohorts almost perfectly, Point-JEPA keeps ACDC apart, and CardiacJEPA mixes all three. Cohort silhouette under this projection: 0.47, 0.13, and -0.01 respectively. CardiacJEPA mixes the three cohorts most, the property that accompanies its best cross-cohort transfer; the quantitative neighbourhood metric in Table 6 uses the held-out protocol above.

## 2.4. Encoder-seed replication

The main transfer table uses one fixed pretraining seed per encoder. Table 7 repeats it with three independent pretraining seeds, reporting seed SD and patient-bootstrap intervals separately.

Table 7. **Encoder-seed replication of the main transfer protocol.** Three independent pretraining seeds per encoder; each MLP cell also averages three head seeds. Cells report MAE mean ± seed SD [patient-bootstrap 95% CI]; EDV/ESV in mL, EF in percentage points. Bold marks the lowest MAE per row group; underline marks the second lowest.

| Head / scope | Encoder | EDV | ESV | EF |
| --- | --- | --- | --- | --- |
| Ridge: within | PointNet | 28.53 ± 2.64 [24.68, 33.53] | <u>22.08 ± 1.40</u> [18.74, 26.44] | 7.53 ± 0.84 [6.85, 8.31] |
| | PointNet++ | 27.42 ± 1.65 [22.11, 33.48] | 22.66 ± 1.46 [19.13, 26.71] | 7.40 ± 0.47 [6.52, 8.30] |
| | Point Transformer | 28.64 ± 0.60 [23.68, 34.87] | 22.43 ± 0.57 [18.80, 27.24] | 7.16 ± 0.50 [6.44, 7.90] |
| | Point-MAE | <u>25.44 ± 2.34</u> [21.48, 30.13] | 25.83 ± 1.64 [22.19, 30.11] | <u>6.39 ± 0.76</u> [5.57, 7.25] |
| | Point-JEPA | 26.58 ± 2.13 [21.69, 32.15] | 28.54 ± 0.65 [23.72, 34.00] | 7.81 ± 0.28 [6.89, 8.80] |
| | CardiacJEPA | **19.84 ± 1.32** [17.12, 22.77] | **21.97 ± 1.10** [20.00, 23.99] | **6.27 ± 0.10** [5.70, 6.82] |
| Ridge: cross | PointNet | 96.06 ± 51.98 [81.24, 112.59] | 55.43 ± 13.36 [48.33, 63.79] | 40.02 ± 39.31 [32.28, 48.37] |
| | PointNet++ | 35.04 ± 4.64 [30.15, 40.67] | <u>30.21 ± 1.63</u> [26.74, 34.09] | **8.98 ± 0.38** [8.21, 9.81] |
| | Point Transformer | **32.08 ± 0.82** [26.76, 38.76] | **28.31 ± 1.84** [24.96, 32.72] | <u>9.01 ± 0.34</u> [8.08, 9.95] |
| | Point-MAE | 183.92 ± 76.63 [179.32, 188.37] | 178.13 ± 99.66 [171.98, 184.35] | 52.61 ± 20.75 [50.85, 54.34] |
| | Point-JEPA | 85.77 ± 30.72 [81.94, 89.69] | 77.07 ± 15.32 [71.81, 82.48] | 24.71 ± 12.11 [23.47, 25.91] |
| | CardiacJEPA | <u>33.79 ± 3.63</u> [30.62, 37.07] | 34.38 ± 3.01 [30.60, 38.36] | 10.49 ± 0.44 [9.51, 11.53] |
| MLP: cross | PointNet | 190.78 ± 206.28 [150.71, 235.20] | 107.20 ± 91.93 [86.97, 129.80] | 34.92 ± 30.12 [28.87, 41.54] |
| | PointNet++ | 39.21 ± 0.48 [33.44, 46.09] | 32.75 ± 1.21 [28.92, 37.54] | **9.27 ± 0.31** [8.61, 9.95] |
| | Point Transformer | <u>35.91 ± 2.00</u> [30.48, 42.46] | <u>31.56 ± 2.33</u> [27.87, 36.33] | <u>9.43 ± 0.64</u> [8.66, 10.23] |
| | Point-MAE | 132.74 ± 62.77 [122.88, 142.48] | 141.55 ± 66.51 [131.20, 151.47] | 25.63 ± 12.27 [23.59, 27.58] |
| | Point-JEPA | 71.77 ± 20.92 [67.38, 76.72] | 84.04 ± 29.54 [80.01, 88.64] | 19.75 ± 6.08 [18.71, 20.81] |
| | CardiacJEPA | **31.05 ± 3.43** [27.96, 34.43] | **29.15 ± 2.35** [25.95, 32.89] | **10.24 ± 0.11** [9.02, 11.40] |

# 3. Analysis of the Training Design

This section transfers the cardiac training recipe to a coordinate-reconstruction objective and to a predictive Point Transformer. The main text isolates the target-selection and alignment components. The main recipe table groups the Point-MAE and Point-JEPA backbone pairs, and the predictive Point Transformer pair is reported below. For Point-MAE and Point Transformer, the no-prior rows are the dedicated exposure-matched recipe controls, trained without augmentation in both conditions. In particular, the Point-MAE control differs from the native-augmentation baseline in the main transfer table. The Point-JEPA pair uses native generic pretraining and CardiacJEPA, respectively; their augmentation and target selection follow their recorded recipes. The pair therefore measures the combined recipe effect.

## 3.1. Cardiac training with a complete Point-MAE encoder

We additionally transfer the cardiac training recipe to the complete public Point-MAE architecture: a twelve-block encoder, four-block decoder, 60% masking, and the native

masked-coordinate Chamfer objective. Two independent runs use the same source schedule, data draws, optimizer budget, loss weights, and no augmentation. The cardiac recipe combines structured target selection, scale conditioning, and cine alignment; the generic recipe uses random targets without those components. Both use stage replay. Thus their contrast measures the combined recipe rather than an individual component or objective.

Table 8. **Complete Point-MAE under the cardiac training recipe.** Cross-cohort EDV/ESV/EF MAE (mL/mL/pp), with a shared frozen MLP head. Each cell averages six directions and three readout seeds. Checkpoints are selected by each stage's validation objective after the stage ends; one pretraining seed per recipe. The CardiacJEPA stage-3 reference (29.96/29.84/10.14) appears in the main ablation table. Bold marks the recipe with lower errors on all three endpoints at that exposure.

| Exposure | Cardiac-recipe Point-MAE | Generic Point-MAE |
|---|---|---|
| Cine | 749.54/858.86/217.06 | **50.12/51.31/12.56** |
| Cine + anatomy | 131.22/208.33/67.08 | 200.72/261.17/42.64 |
| Cine + anatomy + tissue | **103.94/141.89/35.64** | 237.53/248.18/44.65 |

**Stage-wise recipe trajectory.** The two recipes distribute their advantage differently across stages: the generic recipe is strongest in the cine-only stage, while the cardiac recipe gains with every added source and ends ahead at Stage 3. The cardiac recipe is built for the multi-source regime: its structured targets and alignment become effective exactly as the anatomical and tissue sources arrive. The stage-3 paired intervals below compare the two complete recipes on one pretrained model per recipe, with the objectives' native mask fractions as part of the comparison.

Table 9. **Stage-3 complete Point-MAE recipe effect.** Cardiac-recipe minus generic MAE with paired patient 95% CI; negative favours the cardiac recipe. All intervals exclude zero.

| Endpoint | Difference [95% CI] |
|---|---|
| EDV (mL) | -133.59 [-146.63, -120.87] |
| ESV (mL) | -106.29 [-118.69, -94.38] |
| EF (pp) | -9.01 [-11.54, -6.57] |

## 3.2. Cardiac predictive training with Point Transformer

The complete Point Transformer encoder is coupled to the same latent predictor for two training recipes. Both use the same source order, target fraction, 180-epoch budget, and one pretraining seed. The cardiac recipe adds regional targets, scale conditioning, and cine alignment. This tests the combined recipe in a predictive Point Transformer family; the supervised Point Transformer in the main transfer table uses a different objective. The pairing changes the backbone's training stack—it adds a latent predictor and an EMA target encoder—so it is reported here. The shared frozen MLP gives cross-cohort EDV/ESV/EF errors of 94.99/80.09/20.93 for generic training and 44.03/44.03/13.39 for cardiac training. CardiacJEPA gives 29.96/29.84/10.14 under the same head protocol.

Table 10. **Cardiac recipe on a predictive Point Transformer.** Cross-cohort EDV/ESV/EF MAE (mL/mL/pp) with the same frozen MLP protocol as the main recipe table. Both runs couple the complete Point Transformer encoder to a latent predictor and an EMA target encoder. Bold marks the lower-error recipe.

| Cardiac prior | EDV | ESV | EF |
|---|---|---|---|
| Off | 94.99 | 80.09 | 20.93 |
| On | **44.03** | **44.03** | **13.39** |

Table 11. **Cardiac recipe effect in Point Transformer.** Cardiac minus generic MAE with patient-bootstrap 95% CI; all intervals exclude zero.

| Endpoint | Difference [95% CI] |
|---|---|
| EDV (mL) | -50.96 [-58.49, -43.55] |
| ESV (mL) | -36.06 [-42.74, -29.46] |
| EF (pp) | -7.54 [-9.35, -5.88] |

## 3.3. Scale channel and representation content

The main text varies the readout input of the trained model: withholding the explicit scale channel barely changes CardiacJEPA but sharply degrades Point-JEPA and Point-MAE, so the cardiac representation itself carries scale information that the generic features lack. Table 12 reports the paired component effects of the $2 \times 2$ study with patient-bootstrap intervals.

Table 12. **Paired component effects in the $2 \times 2$ study.** Patient-bootstrap 95% intervals of the MAE difference (mL/mL/pp), computed on shared pretraining seeds and patients; pretraining-seed variability is reported separately. Negative favours the first-named component. The interaction measures how much of the regional-target advantage alignment absorbs. Bold marks intervals that exclude zero.

| Paired effect | EDV | ESV | EF |
|---|---|---|---|
| Regional, alignment Off | **-19.98 [-25.52, -14.12]** | -5.99 [-12.68, 0.67] | **-2.59 [-4.26, -1.01]** |
| Regional, alignment On | **-4.15 [-6.68, -1.87]** | -0.20 [-4.22, 3.86] | 0.11 [-1.17, 1.42] |
| Alignment, random targets | **-51.82 [-61.25, -41.29]** | **-44.04 [-51.47, -36.97]** | **-12.11 [-14.46, -9.59]** |
| Alignment, regional targets | **-21.10 [-24.65, -17.55]** | **-28.80 [-34.51, -23.51]** | **-6.54 [-8.81, -4.48]** |
| Interaction | **39.68 [29.27, 49.61]** | **22.40 [10.52, 33.97]** | **6.58 [3.18, 9.92]** |

## 3.4. Source-introduction controls

Tables 14–16 isolate the whole-heart and tissue sources under equal continuation budgets: all four settings share one 100-epoch cine parent and continue for 80 epochs, with the same splits, heads, and evaluation; downstream seeds and patient bootstrap quantify adaptation and sampling uncertainty. **Gains concentrate in the target operating regime.** The added sources deliver their gains where the method is aimed—limited labels and the sparsest inputs (Figure 3, Table 13). With 5% labels, all-source training improves EDV/ESV/EF with paired patient intervals below zero (-1.13/-3.07/-0.49),

and frozen transfer adds an EF gain whose paired interval also excludes zero (-1.12 pp [-2.11, -0.16]). At the sparsest three-plane input, it reduces missing-region $CD^2$, HD, and ASSD, again with intervals below zero; the anatomy source drives most of this completion gain. At higher label budgets and denser inputs, all four settings overlap within their intervals: the additional sources integrate without loss where supervision is already sufficient (non-destructive retention), and the frozen Ridge probe remains stable across configurations. The all-source run is an equal-budget variant of the executed 100/50/30 schedule reported in the main text.

Table 13. **All-source minus cine-only, paired patient differences.** Negative favours all sources; 95% CI from 5,000 paired patient resamples. Bold marks intervals that exclude zero.

| Setting | Endpoint | Difference [95% CI] |
| --- | --- | --- |
| Frozen transfer (MLP) | EDV | -2.81 [-7.04, 1.48] |
| | ESV | -0.36 [-4.05, 3.58] |
| | EF | **-1.12** [-2.11, -0.16] |
| Few-shot, 5% labels | EDV | **-1.13** [-1.76, -0.49] |
| | ESV | **-3.07** [-4.06, -1.99] |
| | EF | **-0.49** [-0.69, -0.27] |
| Completion, 3 planes | $CD^2$ | **-1.81** [-3.23, -0.15] |
| | HD | **-1.56** [-2.20, -0.98] |
| | ASSD | **-0.09** [-0.14, -0.03] |

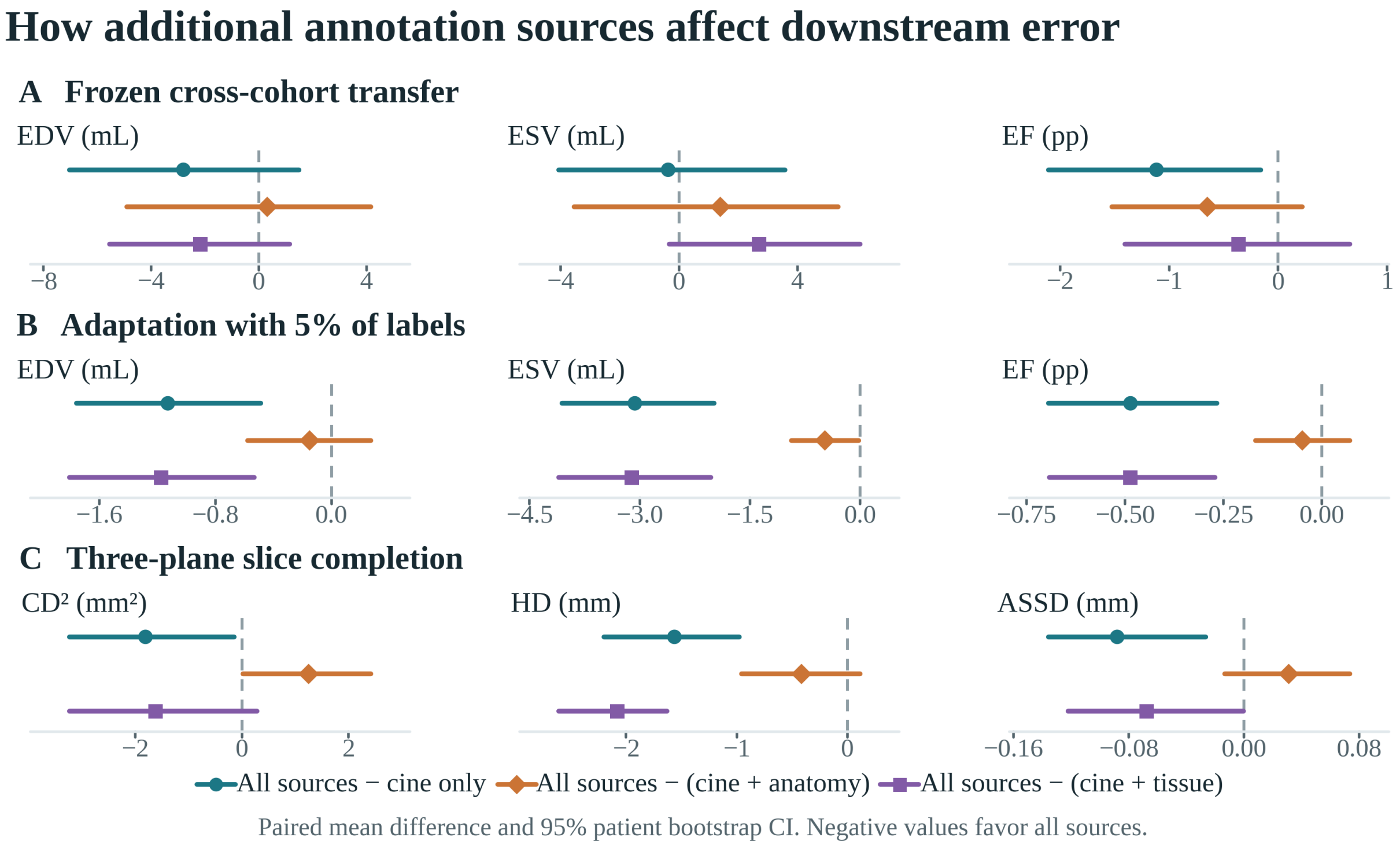


Figure 3. **Patient-paired effects of the additional annotation sources.** All-source minus comparator MAE with 95% patient-bootstrap intervals; negative favours all sources. (A) Frozen cross-cohort transfer; (B) adaptation with 5% of training labels; (C) three-plane slice completion. The gains concentrate at 5% labels and the sparsest input; Table 13 reports the all-source contrast in numbers.

Table 14. **Source-introduction control: frozen cross-cohort transfer.** All four settings share one 100-epoch cine parent and continue for an equal 80-epoch budget; the fixed 180-epoch checkpoints use the same patient split, paired features, scale inputs, and downstream heads. MAE [patient-bootstrap 95% CI]; EDV/ESV in mL, EF in percentage points. The all-source row is an equal-budget control, not the main checkpoint. Bold marks the lowest MAE per head block; underline marks the second lowest.

| Head | Sources | EDV | ESV | EF |
|---|---|---:|---:|---:|
| MLP | Cine only | 32.30 [28.51, 36.46] | 31.69 [28.54, 34.97] | 11.38 [10.19, 12.54] |
| | Cine + anatomy | **29.18** [24.10, 35.14] | <u>29.93</u> [25.40, 35.24] | 10.91 [9.26, 12.78] |
| | Cine + tissue | 31.68 [28.36, 35.30] | **28.64** [25.86, 31.56] | <u>10.63</u> [9.29, 11.92] |
| | All sources | <u>29.49</u> [26.06, 33.12] | 31.33 [27.44, 35.60] | **10.26** [8.88, 11.81] |
| Ridge | Cine only | <u>32.41</u> [28.88, 36.18] | 36.03 [32.63, 39.61] | 11.02 [9.94, 12.13] |
| | Cine + anatomy | **31.92** [27.86, 36.23] | <u>35.52</u> [31.56, 39.57] | 11.16 [9.72, 12.82] |
| | Cine + tissue | 32.43 [28.49, 36.34] | **33.75** [30.61, 37.00] | **10.32** [9.09, 11.52] |
| | All sources | 32.78 [29.67, 35.98] | 39.34 [34.80, 44.72] | <u>11.01</u> [9.87, 12.40] |

Table 15. **Source-introduction control: label-efficient adaptation.** Full-backbone fine-tuning with 5%, 10%, 25%, and 100% of training patients, 50-epoch budget, three downstream seeds; MAE [patient-bootstrap 95% CI]. Bold marks the lowest MAE per label block; underline marks the second lowest.

| Labels | Sources | EDV | ESV | EF |
|---|---|---:|---:|---:|
| 5% | Cine only | 48.15 [42.59, 54.35] | 43.11 [37.46, 49.33] | 12.36 [11.13, 13.62] |
| | Cine + anatomy | <u>47.18</u> [41.58, 53.41] | <u>40.53</u> [34.64, 47.02] | <u>11.93</u> [10.68, 13.22] |
| | Cine + tissue | 48.20 [42.64, 54.40] | 43.16 [37.49, 49.37] | 12.36 [11.13, 13.63] |
| | All sources | **47.03** [41.35, 53.24] | **40.05** [33.98, 46.72] | **11.88** [10.59, 13.20] |
| 10% | Cine only | 46.54 [41.64, 51.95] | 39.67 [34.56, 45.27] | **11.52** [10.46, 12.62] |
| | Cine + anatomy | <u>46.29</u> [41.07, 52.15] | **38.42** [33.02, 44.48] | <u>11.69</u> [10.60, 12.84] |
| | Cine + tissue | **44.88** [39.82, 50.43] | <u>39.54</u> [34.40, 45.22] | 11.83 [10.79, 12.90] |
| | All sources | 46.70 [41.48, 52.49] | 40.38 [35.01, 46.38] | 11.91 [10.81, 13.04] |
| 25% | Cine only | **38.62** [34.57, 43.07] | 33.77 [29.47, 38.59] | 10.57 [9.58, 11.62] |
| | Cine + anatomy | 39.01 [34.96, 43.54] | 33.89 [29.47, 38.90] | <u>10.52</u> [9.50, 11.62] |
| | Cine + tissue | <u>38.86</u> [34.68, 43.60] | **33.61** [29.05, 38.74] | 10.53 [9.52, 11.58] |
| | All sources | 39.03 [34.84, 43.77] | <u>33.65</u> [29.11, 38.67] | **10.39** [9.38, 11.49] |
| 100% | Cine only | 32.30 [29.37, 35.43] | <u>28.41</u> [25.10, 32.02] | **9.69** [8.81, 10.68] |
| | Cine + anatomy | <u>31.33</u> [28.50, 34.44] | 28.92 [25.47, 32.65] | 9.83 [8.90, 10.87] |
| | Cine + tissue | 31.50 [28.73, 34.49] | **28.33** [25.01, 31.97] | <u>9.77</u> [8.84, 10.80] |
| | All sources | **30.87** [27.91, 34.11] | 28.47 [24.88, 32.43] | 9.86 [8.90, 10.92] |

Table 16. **Source-introduction control: slice completion.** Missing-region errors, three-cohort patient means [95% CI]; training uses 5-plane contour inputs. $CD^2$ in $mm^2$; HD95/ASSD in mm. Bold marks the lowest error per plane block; underline marks the second lowest.

| Planes | Sources | $CD^2$ | HD95 | ASSD |
|---|---|---:|---:|---:|
| 3 | Cine only | 28.84 [24.67, 34.80] | 7.76 [7.16, 8.56] | 2.78 [2.64, 2.95] |
| | Cine + anatomy | **25.78** [22.30, 30.39] | **7.30** [6.76, 7.96] | **2.66** [2.54, 2.80] |
| | Cine + tissue | 28.66 [25.13, 33.69] | 7.78 [7.23, 8.53] | 2.76 [2.64, 2.90] |
| | All sources | <u>27.04</u> [22.69, 32.48] | <u>7.64</u> [6.99, 8.35] | <u>2.69</u> [2.54, 2.86] |
| 5 | Cine only | <u>14.72</u> [13.61, 15.98] | <u>5.10</u> [4.90, 5.32] | <u>2.14</u> [2.09, 2.20] |
| | Cine + anatomy | **14.24** [13.13, 15.62] | **5.03** [4.82, 5.31] | **2.10** [2.05, 2.17] |
| | Cine + tissue | 15.89 [14.90, 16.98] | 5.37 [5.14, 5.61] | 2.19 [2.14, 2.25] |
| | All sources | 15.24 [13.94, 17.10] | 5.44 [5.14, 5.82] | 2.14 [2.08, 2.22] |
| 7 | Cine only | <u>12.43</u> [11.69, 13.28] | <u>4.59</u> [4.43, 4.78] | <u>2.01</u> [1.97, 2.05] |
| | Cine + anatomy | **11.93** [11.19, 12.79] | **4.48** [4.35, 4.64] | **1.97** [1.93, 2.02] |
| | Cine + tissue | 13.28 [12.48, 14.17] | 4.78 [4.59, 5.00] | 2.05 [2.01, 2.09] |
| | All sources | 12.90 [12.06, 13.87] | 4.84 [4.60, 5.11] | 2.01 [1.97, 2.06] |

## 3.5. Role of heterogeneous sources

The stages progressively introduce complementary prediction tasks. Cine supplies paired ventricular states; whole-heart annotations expand the anatomical vocabulary; tissue annotations select lesion regions. Replay preserves earlier objectives as new source-specific targets are added. Component and source results are read within their executed training configuration.

# 4. Learning from Heterogeneous Annotations

Differently annotated cohorts constrain one shared cardiac representation. This section examines what that representation retains, in three steps: the matched source controls of Section 3.4 measure the contribution of the anatomy and tissue sources, frozen stage probes track disease, anatomical, and tissue information along the executed training recipe, and disease classification tests cross-cohort semantic reuse

of the final representation. All probes reuse the existing complete-model checkpoints; no encoder is retrained here.

## 4.1. Source contributions at a fixed training budget

Section 3.4 reports the matched controls: four settings share one 100-epoch cine parent and continue for 80 epochs with cine only, cine plus anatomy, cine plus tissue, or all sources, under matched splits, heads, and downstream budgets. **Gains under label scarcity.** With 5% labels, all-source pretraining improves EDV, ESV, and EF with paired intervals below zero ($-1.13\,[-1.76, -0.49]$ mL, $-3.07\,[-4.06, -1.99]$ mL, and $-0.49\,[-0.69, -0.27]$ pp), and frozen cross-cohort EF MAE decreases from 11.38 to 10.26 pp, with a paired difference of $-1.12\,[-2.11, -0.16]$ pp. The additional anatomical and tissue evidence thus supports label-efficient reuse of the cardiac representation.

## 4.2. What is retained across stages

Figure 4 and Table 17 report frozen probes fitted identically to validation-selected Stage 1, 2, and 3 representations. Cine classification uses paired ED/ES features and their difference. Static probes use pooled surface features. Physical-scale inputs are common across stages. Balanced logistic regression uses source-validation selection from the same four regularization values; extent probes use fixed Ridge regression on log-transformed volumes. The encoder receives coordinates and scale, with no disease or tissue class supplied at inference. The stage columns describe knowledge retention under the executed recipe; the fixed-budget controls of Section 3.4 isolate the source contributions.

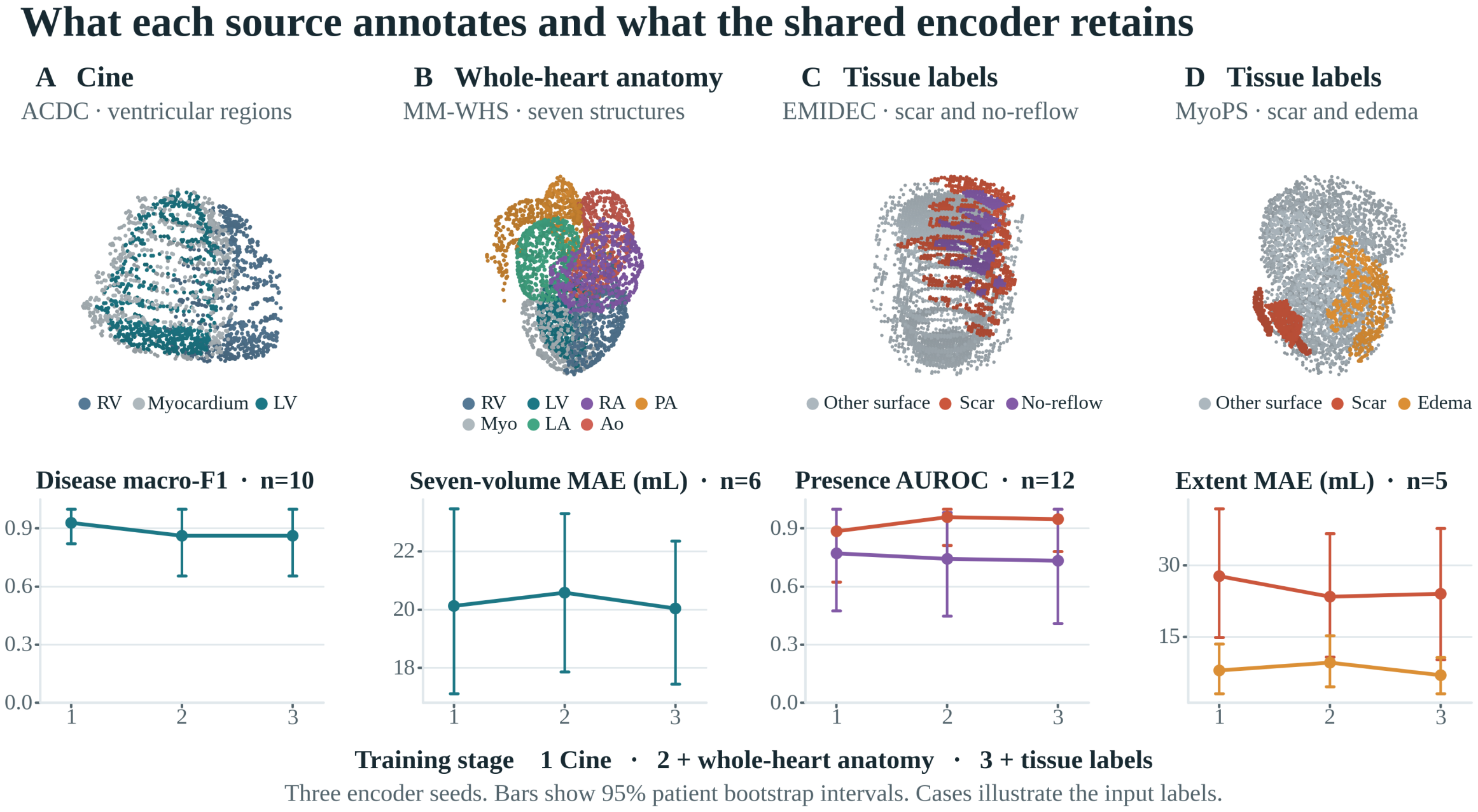



Figure 4. **What each source annotates and what the shared encoder retains.** Top: real annotated surfaces from ACDC (ventricular regions), MM-WHS (seven structures), EMIDEC (scar and no-reflow), and MyoPS (scar and edema). Bottom: the frozen probes of Table 17 at each training stage, averaged over three encoder seeds; bars show 95% patient-bootstrap intervals. Disease, whole-heart, and tissue information are retained as the tissue sources are added, and the tissue-lesion probes improve at Stage 3.

Table 17. **Frozen knowledge probes across the training stages.** Values [patient-bootstrap 95% CI]; $n$ counts held-out patients. Macro-F1 and AUROC are higher-is-better; MAE is lower-is-better. The last column is the patient-paired Stage 3−Stage 1 difference: for macro-F1 and AUROC rows positive means improvement, for MAE rows negative. All MyoPS patients contain both lesions, so scar and edema are separate extent targets.

| Layer | Probe | $n$ | Stage 1 | Stage 2 | Stage 3 | Stage 3−1 [95% CI] |
|---|---|---|---|---|---|---|
| Cine population | ACDC five-class, macro-F1 | 10 | 0.93 [0.82, 1.00] | 0.86 [0.66, 1.00] | 0.86 [0.66, 1.00] | -0.07 [-0.27, +0.09] |
| | M&Ms four-class, macro-F1 | 96 | 0.54 [0.41, 0.64] | 0.49 [0.38, 0.60] | 0.48 [0.38, 0.59] | -0.05 [-0.14, +0.02] |
| Disease transfer | ACDC→M&Ms, macro-F1 | 96 | 0.43 [0.34, 0.52] | 0.36 [0.28, 0.44] | 0.36 [0.28, 0.45] | -0.06 [-0.13, +0.00] |
| | M&Ms→ACDC, macro-F1 | 8 | 0.55 [0.40, 0.67] | 0.54 [0.41, 0.67] | 0.48 [0.34, 0.58] | -0.07 [-0.19, +0.03] |
| Whole-heart | MM-WHS seven-volume MAE (mL) | 6 | 20.13 [17.12, 23.46] | 20.58 [17.87, 23.30] | 20.04 [17.45, 22.35] | -0.09 [-4.71, +4.68] |
| Tissue lesion | EMIDEC scar-presence AUROC | 12 | 0.89 [0.62, 1.00] | 0.96 [0.81, 1.00] | 0.95 [0.78, 1.00] | +0.06 [+0.00, +0.23] |
| | EMIDEC no-reflow-presence AUROC | 12 | 0.77 [0.48, 1.00] | 0.74 [0.45, 0.98] | 0.73 [0.41, 1.00] | -0.04 [-0.22, +0.11] |
| | MyoPS scar-extent MAE (mL) | 5 | 27.72 [14.86, 41.88] | 23.41 [10.77, 36.63] | 24.02 [10.24, 37.75] | **-3.70 [-5.69, -2.03]** |
| | MyoPS edema-extent MAE (mL) | 5 | 7.94 [3.14, 13.56] | 9.58 [4.54, 15.21] | 6.95 [3.11, 10.66] | -0.99 [-3.46, +1.90] |

**Layer-wise retention and gains.** Reading the last column layer by layer: the cine population and disease transfer probes are retained (paired intervals include zero), whole-heart anatomy is unchanged, and the tissue-lesion layer is where Stage 3 improves — scar extent is significantly lower (-3.70 mL [-5.69, -2.03]) and scar presence trends up (+0.06 [+0.00, +0.23]). Staged sources therefore add tissue-lesion content without erasing the cine and anatomical content learned earlier.

## 4.3. Population classification and cross-cohort reuse

Table 18 reports the same frozen logistic-classifier family fitted to six complete encoders with three independent encoder training seeds. ACDC supplies five diagnostic groups. Four shared groups—normal, dilated cardiomyopathy, hypertrophic cardiomyopathy, and right-ventricular abnormality—support ACDC–M&Ms classification transfer in both directions. The source cohort alone supplies classifier training and validation labels.

Table 18. **Disease classification with frozen complete encoders.** Macro-F1, mean ± SD over three encoder training seeds. The same logistic head family and validation rule apply to every encoder. ACDC five-group testing contains 10 patients; shared-group testing contains 8 ACDC and 96 M&Ms patients. Bold marks the best self-supervised row per column.

| Paradigm | Model | ACDC (5) | M&Ms (4) | ACDC→M&Ms | M&Ms→ACDC |
|---|---|---|---|---|---|
| Supervised | PointNet [6] | 0.893 ± 0.107 | 0.440 ± 0.034 | 0.468 ± 0.006 | 0.956 ± 0.077 |
| | PointNet++ [7] | 0.610 ± 0.110 | 0.471 ± 0.072 | 0.383 ± 0.076 | 0.872 ± 0.125 |
| | Point Transformer [9] | 0.740 ± 0.186 | 0.508 ± 0.107 | 0.517 ± 0.068 | 0.828 ± 0.067 |
| Self-supervised | Point-MAE [5] | 0.747 ± 0.075 | **0.555 ± 0.013** | 0.052 ± 0.039 | 0.233 ± 0.078 |
| | Point-JEPA [8] | 0.829 ± 0.056 | 0.482 ± 0.009 | 0.195 ± 0.156 | 0.253 ± 0.265 |
| | CardiacJEPA | **0.862 ± 0.054** | 0.483 ± 0.003 | **0.365 ± 0.030** | **0.478 ± 0.155** |

**Best self-supervised disease transfer.** CardiacJEPA transfers disease information best among the self-supervised encoders in both shared-class directions (0.365/0.478, against 0.195/0.253 for Point-JEPA and 0.052/0.233 for Point-MAE), and stays competitive within ACDC (0.862 against 0.829 for Point-JEPA). The supervised encoders use cine function labels during training and set the upper reference scores. Disease-related information therefore complements the functional transfer measurements in the main paper. The probes use simple supervised heads on the shared latent space; patient-level intervals and encoder-seed SD quantify the two uncertainty sources, and the static EMIDEC, MM-WHS, and MyoPS tests contain 12, 6, and 5 patients. The matched source controls and the larger cine transfer experiments complete the reuse evidence.

# 5. Completion and Functional Evaluation

The completion experiments test whether the learned features support spatial recovery and whether that recovery preserves information for a fixed functional predictor.

## 5.1. Common completion architecture

All encoders retain their complete architectures. A mapping layer brings their features to a common 1,024-dimensional interface, followed by global and local projections to 512 and 256 channels. The official SeedFormer seed generator and upsampling layers predict 256, 512, 2,048, and 8,192 points. The output consists of predicted points. Training uses the original multi-resolution Chamfer and partial-matching losses. The encoder, mapping, and decoder are optimized jointly for 150 epochs. Adam uses initial encoder/decoder

learning rates of $10^{-4}/10^{-3}$, an effective batch of 32, and the same warm-up and decay schedule for every model. Validation CD-L1 selects the checkpoint. All encoders receive the same physical-radius information.

## 5.2. Observations and missing regions

The complete target contains 8,192 surface points. Test masks remove a fixed 25% contiguous surface cap; 2,048 unique visible points form the input. Training draws online caps with missing fractions between 25% and 75%. Masks and patient splits are common across models. PCCN and HeartFormer are paper-based reimplementations that additionally read semantic contour labels; they keep their native decoder sizes (36,000 and 16,384 points) and are uniformly subsampled to 8,192 points for evaluation. The main comparison uses the best validation checkpoint within 150 epochs for every method; with their published budgets (2,000 and 420 epochs), PCCN and HeartFormer select the same checkpoints. For the functional experiment, RV, myocardium, and LV are treated as separate input structures. One model shares its weights across the three structures, with 2,048 observed and 8,192 predicted points per structure.

## 5.3. Point-surface distances

Let $P$ be the predicted points, $Q$ the reference, and $d(p, Q) = \min_{q \in Q} \|p - q\|_2$. Squared Chamfer distance is

$$\mathrm{CD}^2(P, Q) = \frac{1}{|P|} \sum_{p \in P} d(p, Q)^2 + \frac{1}{|Q|} \sum_{q \in Q} d(q, P)^2. \tag{4}$$

Let $\mathcal{D}$ concatenate the directed nearest-neighbour distances from $P$ to $Q$ and from $Q$ to $P$. The reported HD, HD95, and ASSD are $\max \mathcal{D}$, its 95th percentile, and its mean. Full-surface metrics evaluate the entire prediction. Missing-region metrics restrict both sets to the region defined by the withheld reference cap. Distances are restored to physical units before aggregation.

## 5.4. Cap-occlusion benchmark results

The main text reports the clinically motivated sparse-contour variant; here we report the controlled cap-occlusion benchmark. All encoders support plausible recovery under the shared decoder (Table 19). **Cardiac priors improve recovery.** CardiacJEPA improves over its generic Point-JEPA backbone on every metric under the shared decoder, reducing missing-region $\mathrm{CD}^2$ from 28.11 to 23.68 $\mathrm{mm}^2$ and HD95 from 6.95 to 6.14 mm. The remaining gap concentrates in point-wise surface distances, the quantity coordinate reconstruction trains directly: Point-MAE retains the lowest geometric errors (20.12 $\mathrm{mm}^2$ missing $\mathrm{CD}^2$, 5.68 mm HD95), with PointNet++ and CardiacJEPA next. Figure 5 shows the same ordering on individual cases, where residual errors concentrate on the recovered cap.

Table 19. **Cap-occlusion completion with a shared SeedFormer decoder.** All encoders use a common 1,024-dimensional mapping and joint 150-epoch fine-tuning. Cells report full-surface / missing-region errors; $\mathrm{CD}^2$ in $\mathrm{mm}^2$, other distances in mm. Bold marks the lowest error per column; underline marks the second lowest.

| Encoder | $\mathrm{CD}^2$ | HD95 | ASSD |
| --- | --- | --- | --- |
| PointNet [6] | 8.94 / 27.33 | 3.86 / 6.87 | 1.58 / 2.99 |
| PointNet++ [7] | $\underline{\text{7.84 / 22.23}}$ | $\underline{\text{3.60 / 5.84}}$ | $\underline{\text{1.52 / 2.72}}$ |
| Point Transformer [9] | 9.63 / 27.56 | 4.07 / 6.91 | 1.65 / 3.00 |
| Point-MAE [5] | **7.35 / 20.12** | **3.51 / 5.68** | **1.48 / 2.65** |
| Point-JEPA [8] | 9.18 / 28.11 | 3.89 / 6.95 | 1.59 / 3.01 |
| CardiacJEPA | 8.02 / 23.68 | 3.65 / 6.14 | 1.53 / 2.81 |

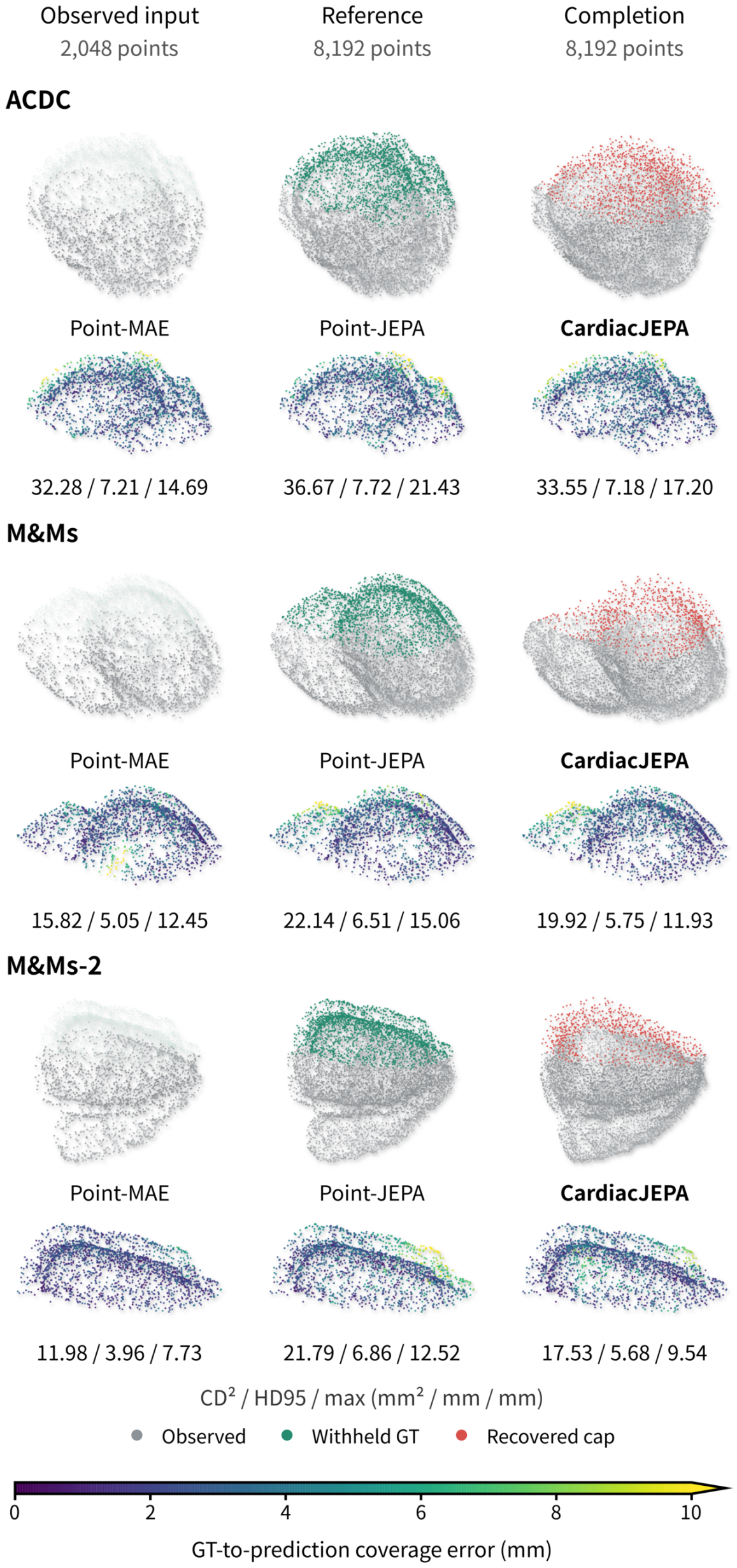


Figure 5. **Recovery of missing cardiac surfaces.** One test case per cine cohort: observed 2,048-point input, 8,192-point reference with the withheld cap, and the completed surface (top); GT-to-prediction coverage error on the missing region for each encoder (bottom), annotated with $CD^2$/HD95/max ($mm^2$/mm/mm). Residual errors concentrate on the recovered cap; Point-MAE and CardiacJEPA show the lowest and most localized errors.

## 5.5. Fixed prediction after completion

The original pretrained encoder supplies paired ED/ES features. For each source cohort, StandardScaler and Ridge ($\alpha = 1$) are fitted on its complete training surfaces and then fixed. Complete-reference, partial, and completed test surfaces pass through this same frozen encoder and regressor. For partial and completed inputs, 682 RV, 682 myocardial, and 684 LV points are assembled into the 2,048-point encoder input. All conditions retain the same reference coordinate frame and physical radius. Because the radius channel and reference frame are common to all three input conditions, the sparse-to-completed changes isolate what the recovered geometry contributes; the scale-only diagnostic in the main text separately bounds what the radii alone predict. The experiment evaluates functional information retained in the surface representation. The fitted head and encoder receive no test-time updates.

Within-cohort results average three cohort directions; cross-cohort results average the six ordered directions. Patient bootstrap resamples within target cohort and couples both phases, input conditions, and repeated source directions.

## 5.6. Cap-occlusion functional readout

Table 20 tests whether recovering geometry also restores functional information accessible to a fixed predictor. **Recovered surfaces restore functional signal.** Withholding anatomy raises functional errors for every encoder, and the recovered surface removes most of that increase. CardiacJEPA shows the lowest partial errors (37.42/36.37 mL, 9.89 pp) and the lowest completed EDV and EF errors (29.58 mL, 10.25 pp); Point Transformer retains the lowest completed ESV (34.01 mL against 35.00 mL for CardiacJEPA). The geometric ranking does not carry over to function: Point-MAE, with the best surface distances, yields the highest completed EF error (12.25 pp), while the latent-predictive encoders preserve more function-relevant content through recovery. Completed surfaces retain a residual gap to their complete reference, concentrated in the recovered cap.

Table 20. **Volume and ejection fraction prediction after cap-occlusion completion.** The original pretrained encoder and a source-fitted regressor are fixed across all three input conditions. Cells report EDV/ESV/EF MAE (mL/mL/pp), averaged over the three within-cohort directions; the complete rows match the Ridge-within column of the main transfer table. Bold marks the lowest MAE per input condition; underline marks the second lowest.

| Model | Complete reference | Partial surface | Completed surface |
| --- | --- | --- | --- |
| Point Transformer [9] | 29.03/<u>22.23</u>/7.63 | 47.67 / <u>42.00</u> / 10.72 | <u>34.61</u> / **34.01** / <u>10.40</u> |
| Point-MAE [5] | <u>22.74</u>/25.85/<u>7.14</u> | <u>45.55</u> / 46.79 / <u>10.55</u> | 38.11 / 42.75 / 12.25 |
| Point-JEPA [8] | 24.12/28.43/7.48 | 48.45 / 46.85 / 11.03 | 35.06 / 44.94 / 12.79 |
| CardiacJEPA | **18.57 / 22.19 / 6.39** | **37.42 / 36.37 / 9.89** | **29.58** / <u>35.00</u> / **10.25** |

## 5.7. Sparse short-axis contour inputs

The cap-occlusion benchmark withholds a contiguous surface region; a clinically motivated variant instead observes only 2D contours. Contours are subsampled by arc length from annotated short-axis stacks, using five planes in training and 3/5/7 planes at test; 2,048 observed points are completed to 8,192 with the same shared mapping, official SeedFormer decoder, and 150-epoch budget. This task reproduces the

clinical sparse-stack setting through controlled subsampling of annotated stacks. Table 21 reports missing-region and whole-surface errors. **CardiacJEPA and HeartFormer lead throughout.** CardiacJEPA gives the lowest missing-region $CD^2$ at every plane count, followed by HeartFormer, and the lowest whole-surface $CD^2$ and HD95 at every plane count. Both clearly improve over the generic encoders and PCCN. Figure 6 compares the three learned encoders on the same 3-plane cases.

Table 21. **Sparse short-axis contour completion, all methods.** Missing-region and whole-surface errors on the 267 test patients; training observes 5-plane contour inputs. PCCN and HeartFormer are paper-based reimplementations that additionally read semantic contour labels. $CD^2$: $mm^2$; HD95: mm. Bold marks the lowest error per column and plane block; underline marks the second lowest.

| Planes | Encoder | Missing region | | Whole surface | |
|---|---|---|---|---|---|
| | | $CD^2$ | HD95 | $CD^2$ | HD95 |
| 3 | PCCN | 23.75 | **6.61** | 23.02 | 6.50 |
| | Point-MAE | 25.51 | 7.27 | 22.91 | 6.84 |
| | Point-JEPA | 33.17 | 8.32 | 29.50 | 7.87 |
| | HeartFormer | 23.10 | 6.70 | 20.94 | 6.45 |
| | CardiacJEPA | **22.55** | 6.78 | **20.23** | **6.37** |
| 5 | PCCN | 16.75 | 5.24 | 16.20 | 5.13 |
| | Point-MAE | 14.26 | 5.11 | 12.26 | 4.72 |
| | Point-JEPA | 17.50 | 5.74 | 15.18 | 5.33 |
| | HeartFormer | 13.27 | 4.75 | 11.45 | 4.53 |
| | CardiacJEPA | **12.71** | **4.65** | **11.04** | **4.34** |
| 7 | PCCN | 16.59 | 5.18 | 15.94 | 5.06 |
| | Point-MAE | 13.46 | 4.90 | 11.32 | 4.48 |
| | Point-JEPA | 14.21 | 5.06 | 12.18 | 4.66 |
| | HeartFormer | 12.99 | 4.39 | 10.14 | 4.16 |
| | CardiacJEPA | **11.36** | **4.33** | **9.71** | **4.00** |

## 5.8. Volume and EF from sparse and completed contours

The fixed functional readout also applies to this task. ED/ES global features, their difference, and both physical radii pass through the frozen encoder and the source-fitted Ridge head; no head is refitted on sparse or completed inputs. **Completion restores volume and EF signal.** Table 23 shows that completion recovers a large share of the functional signal for CardiacJEPA at every plane count (paired completed-minus-sparse EF difference at five planes: -7.05 pp [-9.39, -4.85]); Point-JEPA gains no EF benefit at five and seven planes (2.21 [-0.04, 4.50] and 5.20 [3.38, 6.93]). The same-format complete reference differs from the original point-format reference mainly through sampling normalization; the original-format values match the main transfer table. Table 22 quantifies this shift: it moves every encoder, and most strongly Point-MAE, whose frozen features are the least specific to cardiac function; within cohorts, CardiacJEPA is the least affected (18.57 to 25.57 EDV). EF is predicted by the head directly and is not recomputed from predicted volumes.

Table 22. **Sampling-format shift of the complete reference.** EDV/ESV/EF MAE (mL/mL/pp), frozen Ridge heads. Original: the Table-1 point format. Same-format: 2,048 points re-sampled from the 8,192-point surface with per-input centring and max-radius normalization, matching the sparse and completed inputs. Bold marks the lowest MAE per scope-format row; underline marks the second lowest.

| Scope | Encoder | Format | EDV | ESV | EF |
|---|---|---|---|---|---|
| Within | CardiacJEPA | Original | **18.57** | **22.19** | **6.39** |
| | | Same-format | **25.57** | **28.74** | **7.72** |
| | Point-JEPA | Original | 24.12 | 28.43 | 7.48 |
| | | Same-format | 43.39 | 50.09 | 12.61 |
| | Point-MAE | Original | 22.74 | 25.85 | 7.14 |
| | | Same-format | 103.04 | 183.22 | 34.15 |
| Cross | CardiacJEPA | Original | **33.01** | **37.44** | **10.29** |
| | | Same-format | **41.17** | **39.66** | **9.63** |
| | Point-JEPA | Original | 76.13 | 73.27 | 18.44 |
| | | Same-format | 66.59 | 66.78 | 19.26 |
| | Point-MAE | Original | 265.89 | 289.01 | 74.86 |
| | | Same-format | 203.30 | 275.68 | 60.49 |

Table 23. **Volume and EF from sparse and completed surfaces, full plane sweep.** Frozen encoder with a source-fitted Ridge head (no refit on sparse or completed inputs); cross-cohort EDV/ESV/EF MAE (mL/mL/pp). Complete is a same-format surface reference; the original-format reference appears in the main transfer table. Bold marks the lowest error among encoders sharing an input condition; underline marks the second lowest.

| Encoder | Input | Planes | EDV | ESV | EF |
|---|---|---|---|---|---|
| CardiacJEPA | Complete surface | – | **41.17** | **39.66** | **9.63** |
| | Sparse contours | 3 | 181.90 | 149.90 | 31.15 |
| | Completed | 3 | 50.64 | 51.66 | 13.55 |
| | Sparse contours | 5 | **91.16** | **77.90** | 18.78 |
| | Completed | 5 | **45.08** | **46.65** | **11.73** |
| | Sparse contours | 7 | 67.19 | 59.04 | 14.33 |
| | Completed | 7 | 47.14 | 48.88 | 11.27 |
| Point-JEPA | Complete surface | – | 66.59 | 66.78 | 19.26 |
| | Sparse contours | 5 | 141.25 | 123.28 | **15.38** |
| | Completed | 5 | 64.67 | 60.65 | 17.59 |
| Point-MAE | Complete surface | – | 203.30 | 275.68 | 60.49 |
| | Sparse contours | 5 | 285.25 | 306.16 | 94.63 |
| | Completed | 5 | 191.19 | 280.37 | 61.90 |

Table 24. **Within-cohort readout for the sparse-contour task.** Same frozen encoder and source-fitted Ridge head; EDV/ESV/EF MAE (mL/mL/pp) averaged over the three within-cohort directions. Bold marks the lowest error among encoders sharing an input condition; underline marks the second lowest.

| Encoder | Input | Planes | EDV | ESV | EF |
|---|---|---|---|---|---|
| CardiacJEPA | Complete surface | – | **25.57** | **28.74** | **7.72** |
| | Sparse contours | 3 | 176.15 | 137.70 | 34.41 |
| | Completed | 3 | 51.41 | 48.51 | 12.67 |
| | Sparse contours | 5 | $\underline{94.19}$ | $\underline{74.65}$ | 20.64 |
| | Completed | 5 | **40.01** | **46.21** | **11.65** |
| | Sparse contours | 7 | 71.70 | 63.28 | 16.31 |
| | Completed | 7 | 40.16 | 44.63 | 11.33 |
| Point-JEPA | Complete surface | – | $\underline{43.39}$ | $\underline{50.09}$ | $\underline{12.61}$ |
| | Sparse contours | 5 | 136.94 | 79.07 | $\underline{17.80}$ |
| | Completed | 5 | $\underline{59.09}$ | $\underline{74.33}$ | $\underline{15.12}$ |
| Point-MAE | Complete surface | – | 103.04 | 183.22 | 34.15 |
| | Sparse contours | 5 | **71.22** | **45.68** | **13.61** |
| | Completed | 5 | 134.69 | 235.02 | 38.85 |

**Mesh-free functional readout.** Table 24 repeats the readout within cohorts. Completion again reduces CardiacJEPA’s errors at every plane count; the reconstruction-trained Point-MAE is inconsistent here, scoring better on sparse contours than on its own completed surfaces—its frozen features simply carry little functional structure. A mesh-based direct-volume alternative yields watertight meshes for only 29.8% (Poisson) and 13.1% (ball-pivoting) of the 168 validation LV surfaces, so the fixed learned readout is the reliable functional evaluation.

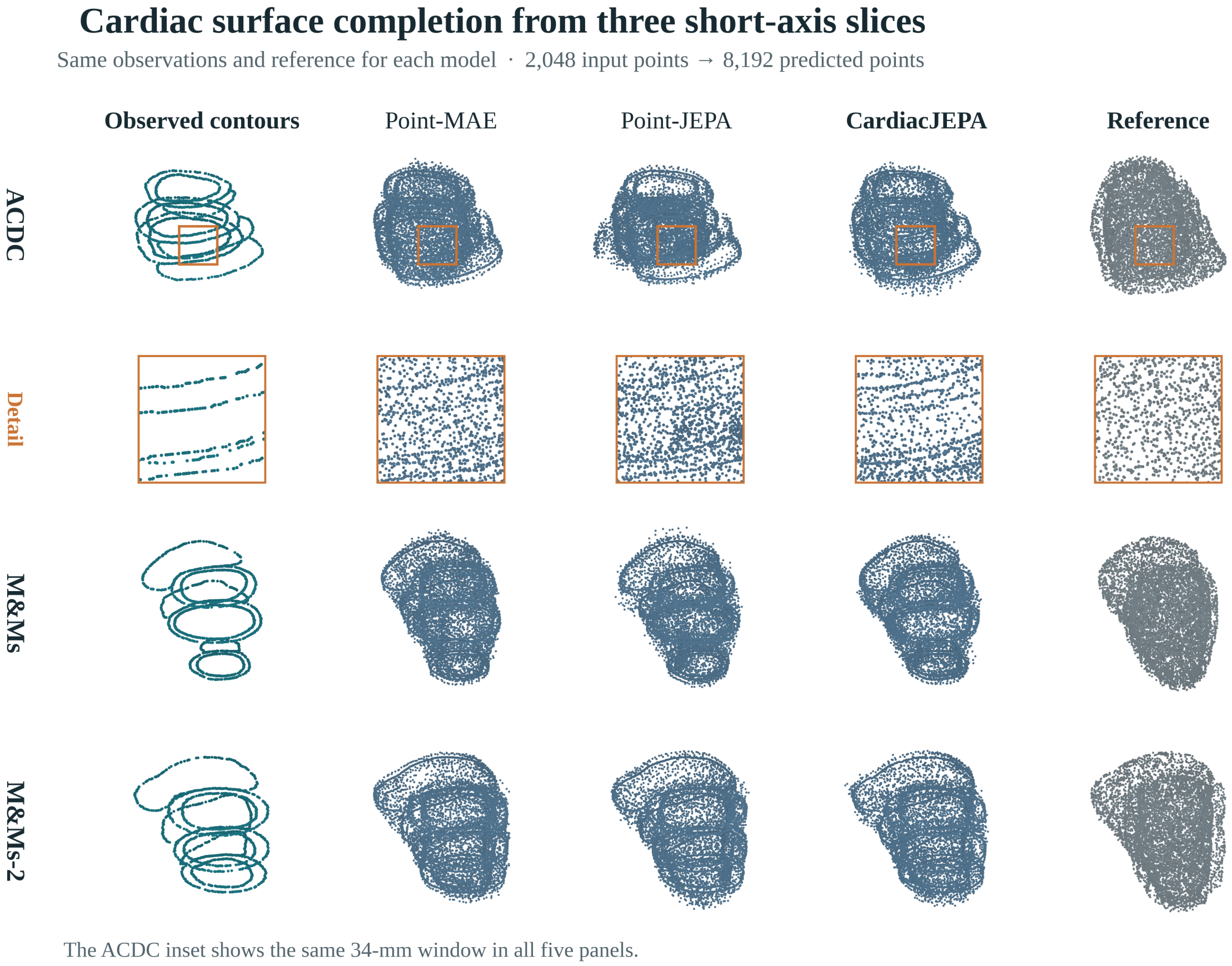



Figure 6. **Completion from three short-axis slices, compared across encoders.** Same 3-plane observation and complete reference for each model; one test case per cine cohort, with a shared 34-mm detail window on the ACDC case. Point-MAE and CardiacJEPA produce dense, coherent surfaces; the generic Point-JEPA echoes the input contour pattern in the missing region.

## 6. Discussion

**Why the design transfers.** Source-adapted targets share a predictive space across heterogeneous labels. Scale preserves size, alignment connects source distributions, and replay retains earlier prediction constraints. Cross-cohort and scarce-label tests examine complementary aspects of representation reuse. Global features support patient-level prediction, while local tokens expose geometry to the completion decoder. Their evaluation links shared cardiac content to both functional measurements and spatial recovery.

**Interaction with the pretraining objective.** Cardiac priors improve all three backbone families—Point-MAE and Point-JEPA in the main recipe table and the predictive Point Transformer above—with by far the largest gain for the latent-prediction objectives. The recipe therefore interacts with the prediction objective as well as regional annotations. These backbone pairs measure the combined recipe; the auxiliary controls examine its components.

**Connecting transfer to reconstruction.** The two tasks assess complementary uses of one prior: interpreting another cohort's features with a source-trained head, and recovering absent anatomy through local features. Fixed functional prediction after completion connects them. Geometric distance and functional prediction then describe distinct properties of the same recovered surface.

**Frequency bias of latent prediction.** Joint-embedding prediction reconstructs withheld content in feature space, so fine detail that cannot be predicted from context carries no training signal and is discarded [1]. The objective is therefore insensitive to high-frequency surface variation and favours low-frequency structure shared across patients; coordinate reconstruction is penalized point-wise and must retain that detail [3, 5]. Volumes and ejection fraction depend on global, low-frequency shape, and latent-predictive features estimate them accurately, while dense completion metrics score exactly the fine geometry the objective discards, leaving reconstruction-trained encoders a small advantage. The same distinction explains why the cardiac recipe improves both predictive families but interacts differently with coordinate reconstruction. The architecture divides labour accordingly: the global and regional latent representation supports cross-centre transfer and functional prediction, while routed local tokens support geometric surface completion.

**Evaluation and scope.** Frozen probes measure accessible information; fine-tuning assesses adaptation. Complete CMR/CT surfaces train the prior. Sparse MRI contours and localized echo views motivate its acquisition-specific inputs [2, 4]. Controlled occlusions measure missing-anatomy recovery, and cine feature alignment regularizes cross-cohort statistics. Coupling the prior to real contours and residual slice motion defines its next acquisition-level validation.

## References



[1] Mahmoud Assran, Quentin Duval, Ishan Misra, Piotr Bojanowski, Pascal Vincent, Michael Rabbat, Yann LeCun, and Nicolas Ballas. Self-supervised learning from images with a joint-embedding predictive architecture. In *2023 IEEE/CVF Conference on Computer Vision and Pattern Recognition (CVPR)*, pages 15619–15629. IEEE, 2023.

[2] Marcel Beetz, Abhirup Banerjee, Julius Ossenberg-Engels, and Vicente Grau. Multi-class point cloud completion networks for 3d cardiac anatomy reconstruction from cine magnetic resonance images. *Medical image analysis*, 90:102975, 2023.

[3] Kaiming He, Xinlei Chen, Saining Xie, Yanghao Li, Piotr Dollár, and Ross Girshick. Masked autoencoders are scalable vision learners. In *2022 IEEE/CVF conference on computer vision and pattern recognition (CVPR)*, pages 15979–15988. IEEE, 2022.

[4] Lucas Iijima, Yihao Luo, Dario Sesia, Amit Kaura, Jamil Mayet, and Choon Hwai Yap. Echopose: 6d pose estimation of sparse echocardiograms for left-ventricular 3d shape reconstruction. In *IEEE/CVF Conference on Computer Vision and Pattern Recognition, CVPR 2026, Denver, CO, USA, June 3-7, 2026*, pages 22753–22762. Computer Vision Foundation, 2026.

[5] Yatian Pang, Wenxiao Wang, Francis E. H. Tay, Wei Liu, Yonghong Tian, and Li Yuan. Masked autoencoders for point cloud self-supervised learning. In *Computer Vision – ECCV 2022*, pages 604–621, Cham, 2022. Springer Nature Switzerland.

[6] Charles R Qi, Hao Su, Kaichun Mo, and Leonidas J Guibas. Pointnet: Deep learning on point sets for 3d classification and segmentation. In *Proceedings of the IEEE conference on computer vision and pattern recognition*, pages 652–660, 2017.

[7] Charles Ruizhongtai Qi, Li Yi, Hao Su, and Leonidas Guibas. Pointnet++: Deep hierarchical feature learning on point sets in a metric space. 2017.

[8] Ayumu Saito, Prachi Kudeshia, and Jiju Poovvancheri. Point-jepa: A joint embedding predictive architecture for self-supervised learning on point cloud. pages 7348–7357, 2025.

[9] Hengshuang Zhao, Li Jiang, Jiaya Jia, Philip HS Torr, and Vladlen Koltun. Point transformer. In *Proceedings of the IEEE/CVF international conference on computer vision*, pages 16259–16268, 2021.


\end{document}